\documentclass[10pt]{article}

\usepackage{longcat_style}
\usepackage[utf8]{inputenc}
\usepackage[T1]{fontenc}
\usepackage{microtype}
\usepackage{amsmath,amssymb,amsthm}
\usepackage{graphicx}
\usepackage{booktabs}
\usepackage{tabularx}
\usepackage{multirow}
\usepackage{array}
\usepackage[table]{xcolor}
\usepackage{tikz}
\usepackage{ragged2e}
\usepackage{enumitem}
\usepackage{placeins}
\usepackage{flafter}
\usepackage{algorithm}
\usepackage{algpseudocode}
\usepackage[numbers,sort&compress]{natbib}
\PassOptionsToPackage{hyphens}{url}
\usepackage{url}

\usepackage[
  colorlinks=true,
  linkcolor=seblue,
  citecolor=segreen,
  urlcolor=seblue
]{hyperref}

\usepackage{amsmath,amsfonts,bm}

\def\eqref#1{equation~\ref{#1}}

\def\1{\bm{1}}

\DeclareMathAlphabet{\mathsfit}{\encodingdefault}{\sfdefault}{m}{sl}
\SetMathAlphabet{\mathsfit}{bold}{\encodingdefault}{\sfdefault}{bx}{n}

\newcommand{\SysName}{StackEvolve}

\definecolor{senavy}{HTML}{1E293B}
\definecolor{segreen}{HTML}{0F766E}
\definecolor{seblue}{HTML}{1D4ED8}
\definecolor{muted}{HTML}{475569}
\definecolor{rowtint}{HTML}{F4F8F7}
\definecolor{seabsbg}{HTML}{F5F7FA}
\definecolor{seabsbd}{HTML}{D5DFE9}
\definecolor{cardokbg}{HTML}{F3FAF8}
\definecolor{cardokbd}{HTML}{B7DDD6}
\definecolor{cardnobg}{HTML}{FDF5F5}
\definecolor{cardnobd}{HTML}{EBC6C6}
\definecolor{cardnotxt}{HTML}{9F2B2B}
\definecolor{cardwarnbg}{HTML}{FCF9F2}
\definecolor{cardwarnbd}{HTML}{E6D3B1}
\definecolor{cardwarntxt}{HTML}{8C5A1B}

\setlist[itemize]{leftmargin=1.4em,itemsep=2pt,topsep=3pt,parsep=0pt}
\setlist[enumerate]{leftmargin=1.4em,itemsep=2pt,topsep=3pt,parsep=0pt}
\newcolumntype{Y}{>{\raggedright\arraybackslash}X}

\graphicspath{{figures/}}
\title{StackEvolve: How Much Faster Can AI Make State-of-the-Art LLM Systems?}
\author{
Haoyu Zheng\textsuperscript{1,2,$\dagger$}, Zhengyu Chen\textsuperscript{1,*},
Huaisheng Zhu\textsuperscript{1}, \\
\textbf{Teng Xiao\textsuperscript{3}, Jingang Wang\textsuperscript{1},
Wenqiao Zhang\textsuperscript{2,*}} \\[4pt]
\textsuperscript{1}Meituan LongCat Team \quad \textsuperscript{2}Zhejiang University \quad \textsuperscript{3}Allen Institute for AI
}
\renewcommand{\shorttitle}{StackEvolve: How Much Faster Can AI Make State-of-the-Art LLM Systems?}
\renewcommand{\headeright}{Preprint}

\hypersetup{
  pdftitle={StackEvolve: How Much Faster Can AI Make State-of-the-Art LLM Systems?},
  pdfauthor={Haoyu Zheng, Zhengyu Chen, Huaisheng Zhu, Teng Xiao, Jingang Wang, Wenqiao Zhang}
}

\begin{document}
\maketitle
\begingroup
\renewcommand{\thefootnote}{\fnsymbol{footnote}}
\footnotetext[2]{Work done during an internship at Meituan.}
\footnotetext[1]{Corresponding authors.}
\endgroup

\begin{abstract}
The efficiency of large language model (LLM) training and serving infrastructure directly governs the pace and cost of frontier AI scaling, yet modern multi-GPU stacks---coupling hybrid attention, Mixture-of-Experts routing, long-context reinforcement learning (RL), and colocated rollout engines---continuously shift cross-layer bottlenecks faster than manual engineering can exhaust.
While coding agents can now optimize isolated GPU kernels under deterministic oracles, how much faster can autonomous agents make full, state-of-the-art LLM training and serving systems?
We introduce \SysName{}, a multi-agent framework for continuous full-stack LLM system evolution.
Rather than sampling one-shot patches or retaining a flat archive of accepted diffs, concurrent coding agents synthesize improvements from prior systems techniques, targeted profiling and hardware microprobes, and a verifier-sealed record of earlier experiments---a loop we call \emph{grounded compounding}.
Preserving scoped failure boundaries alongside verified wins lets later agents distinguish a \emph{failed experiment} from a \emph{failed idea} and a \emph{local gain} from a \emph{transferable mechanism}, while a small frozen verification core keeps shared context trustworthy despite cluster drift, order bias, and silent contract regressions.
Deployed across 8-GPU training and serving stacks (\texttt{verl}, \texttt{Slime}, \texttt{vLLM}, and \texttt{SGLang}) on \texttt{Qwen3.5-35B-A3B}, \SysName{} discovers cross-layer mechanisms such as three-stage lockstep FSDP scheduling, accelerates live 262k coding-agent RL by $2.32\times$ in paired runs, and more than halves 60-step cumulative training time at comparable SWE-Pro accuracy.
On fixed-replay RL at matched BF16 precision, the evolved stack outperforms default upstream \texttt{verl} by up to $1.64\times$---and outpaces \texttt{Slime} and \texttt{Miles}---while reaching $1.53\times$ with full recipes over upstream speculative decoding.
Unchanged, it accelerates dense \texttt{Qwen3.5-9B} math RL by $1.65\times$, while five agent-discovered \texttt{SGLang} optimizations---spanning kernels and session-aware routing---ported onto upstream \texttt{SGLang 0.5.23+} raise multi-turn SWE-Pro serving throughput by $+15.6\%$.
Together, these results show that autonomous coding agents can continuously outperform human-engineered state-of-the-art LLM systems while preserving measured training quality and explicit parity contracts.

\vspace{3pt}
\noindent\textbf{Project Page:} \href{https://chihaya-anon-chan.github.io/StackEvolve/}{\texttt{StackEvolve}}
\end{abstract}

\begin{figure}[t!]
  \centering
  \includegraphics[width=\textwidth]{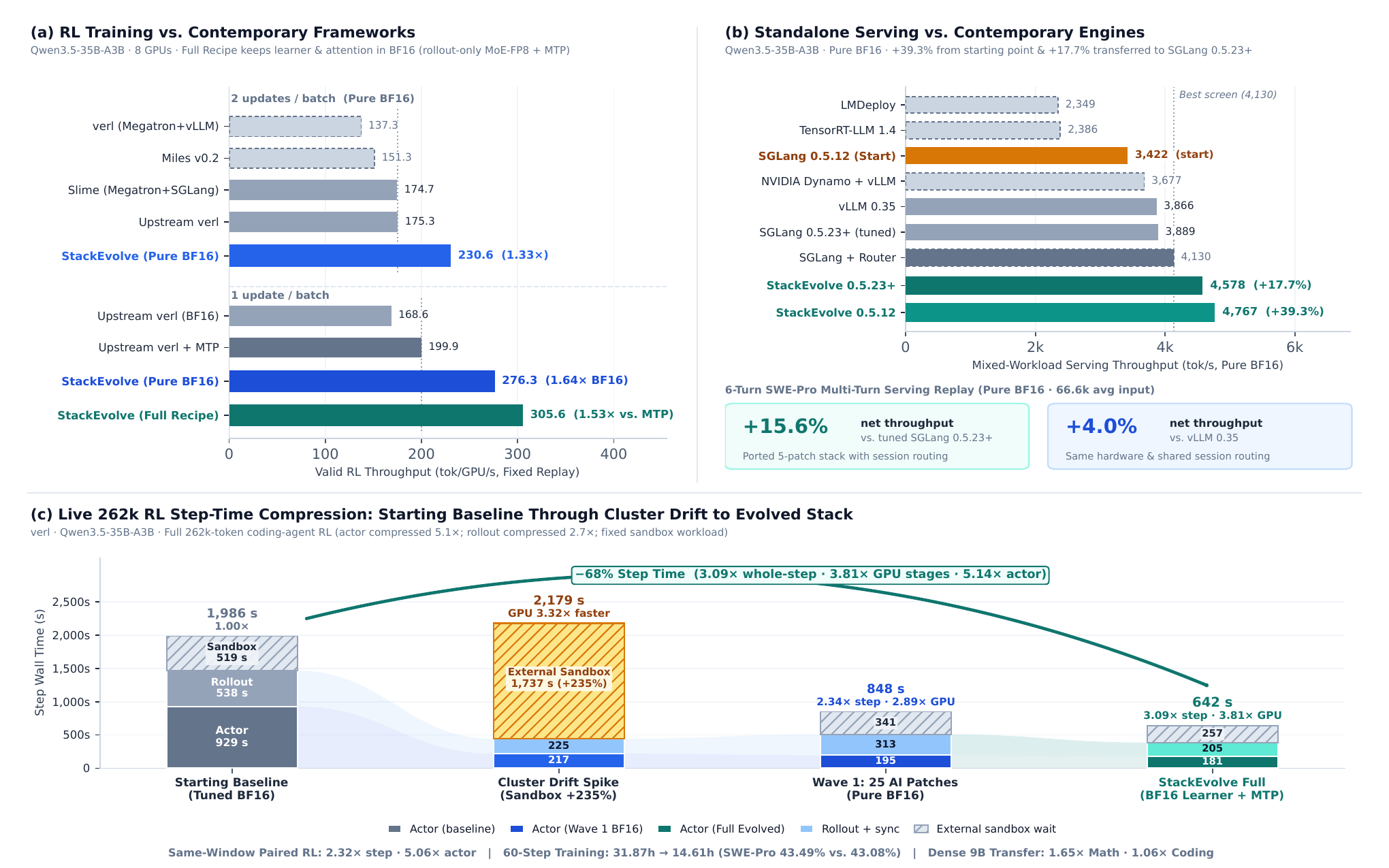}
  \caption{\textbf{\SysName{} dramatically accelerates starting LLM stacks and outperforms contemporary RL and serving frameworks on \texttt{Qwen3.5-35B-A3B} (8-GPU nodes; precision regimes and protocols strictly separated).} (a)~\emph{Fixed-replay RL}: at matched pure BF16, evolved \texttt{verl} leads default upstream \texttt{verl} by $1.33\times$ (two updates/batch, paired) and $1.64\times$ (one update/batch, $276.3$ vs.\ $168.6$\,tok/GPU/s), reaching $305.6$\,tok/GPU/s with selective MoE-FP8 and speculative decoding ($1.53\times$ vs.\ upstream native MTP; dashed edges~$=$~supplementary/smoke; Table~\ref{tab:rl_fixed_replay}). (b)~\emph{Standalone BF16 serving}: on the 192-request mixed replay (top; solid~$=$~paired, dashed edges~$=$~single-node screen), evolution climbs $+39.3\%$ from \texttt{SGLang 0.5.12} (amber) and five discoveries ported onto frozen \texttt{SGLang 0.5.23+} gain $+17.7\%$; on the separate six-turn SWE-Pro replay (bottom cards), the port gains $+15.6\%$ over tuned \texttt{SGLang 0.5.23+} and $+4.0\%$ over sticky-routed \texttt{vLLM 0.35.0} (Tables~\ref{tab:sglang_sixturn}--\ref{tab:sglang_ablation_screen}). (c)~\emph{Live 262k RL compression}: compounding optimization waves cut step time $68\%$ from $1,986$ to $642$\,s ($3.81\times$ non-environment, $3.09\times$ whole-step; same-window paired $2.32\times$ step / $5.06\times$ actor; 60-step training $31.87\to 14.61$\,h) even while a $+235\%$ external sandbox spike temporarily masked a $3.32\times$ GPU speedup (Table~\ref{tab:verl_attr}).}
  \label{fig:hero}
\end{figure}

\section{Introduction}
\label{sec:intro}

Modern large language model (LLM) post-training and agentic serving run on deeply coupled multi-GPU stacks that intertwine hybrid linear and full attention, sparse Mixture-of-Experts (MoE) routing, untruncated 262k-token sequences, distributed collectives, and colocated train--rollout memory handoffs.
In such coupled pipelines, bottlenecks rarely sit still: compressing actor updates immediately exposes rollout decoding, weight synchronization, or cross-replica routing.
Because rapid architecture and workload shifts continuously open new cross-layer headroom that periodic manual tuning is slow to exhaust, even actively maintained production frameworks---\texttt{verl}, \texttt{Slime}, \texttt{vLLM}, and \texttt{SGLang} \cite{sheng2024hybridflow,fu2025areal}---leave substantial end-to-end performance on the table.
This raises a central question: \emph{how much faster can autonomous coding agents make state-of-the-art LLM training and serving systems through continuous full-stack evolution?}

Two active lines of work take promising steps toward autonomous systems optimization.
First, evolutionary code search and kernel agents---such as FunSearch, AlphaEvolve, ADRS, and KernelAgent \cite{romeraparedes2024funsearch,novikov2025alphaevolve,cheng2025adrs,cheng2026kernelagent}, alongside recent serving and RL harness agents \cite{zai2026infra,chen2026evotrainer}---achieve strong gains on isolated GPU kernels, self-contained algorithms, or single-stage benchmarks where fast, deterministic oracles cleanly score each edit.
Second, self-improving and memory-augmented agent frameworks---such as the Darwin G\"odel Machine, Hyperagents, ACE, and PACEvolve \cite{zhang2025dgm,zhang2026hyperagents,zhang2025ace,yan2026pacevolve}---iterate over multi-step edits using patch archives or agent-written memory under fixed software benchmarks.
Yet moving from isolated kernels and clean software benchmarks to live, distributed 8-GPU LLM infrastructure exposes two structural obstacles that stall both one-shot synthesis and flat evolutionary archives---and directly motivate our design:
\begin{enumerate}
  \item \textbf{Flat patch archives erase the empirical knowledge needed to compound.}
  Retaining only a list of accepted diffs tells subsequent search neither \emph{why} a rejected attempt failed nor \emph{where} a local speedup stops holding.
  Consider two failure modes from our live RL and serving campaigns.
  In one case, three concurrently merged patches triggered an out-of-memory (OOM) crash during full-step RL training and were rolled back together; yet the $35.95$\,GB/rank staging-buffer leak came from a single sibling patch, while another patch in the batch was a valid zero-copy weight-view fusion that cut rollout latency by $3.0\%$ for only $7.5$\,MB of overhead (Section~\ref{sec:case_zerocopy}).
  In another case, a transposed-weight matrix-vector kernel raised \texttt{vLLM} throughput by $+2.65\%$ on one MoE projection, yet generalizing the same mechanism across five other layer families regressed throughput by $-8.90\%$ or crashed at startup (Section~\ref{sec:case_cliff}).
  Without failure-aware records and targeted hardware microprobes, autonomous search cannot distinguish a \emph{failed experiment} from a \emph{failed idea}, or a \emph{local gain} from a \emph{transferable mechanism}---so it abandons salvageable ideas, repeats dead ends, or plateaus after shallow configuration tweaks.

  \item \textbf{Unreliable live measurements poison multi-agent search.}
  On shared 8-GPU clusters, naive wall-clock benchmarking fails along three axes: during our 262k coding-agent RL campaign, external container-pool drift of $+235\%$ turned a $3.32\times$ faster GPU stack into a $9.7\%$ slower raw step (Figure~\ref{fig:hero}c); in single-order timing, a candidate appearing $+18.5\%$ faster lost $-2.4\%$ when run order was reversed on the same node; and dozens of faster patches silently violated gradient parity, workload volume, random-seed diversity, or latency contracts.
  In continuous multi-agent evolution, measurement errors are not isolated: a single spurious merge or corrupted profile propagates straight into the trunk and shared context inherited by every subsequent worker, collapsing later search waves.
\end{enumerate}

\paragraph{Continuous Full-Stack Evolution via Grounded Compounding.}
To overcome the first obstacle, we introduce \SysName{}, an asynchronous, target-agnostic multi-agent framework built around \emph{grounded compounding} (Figures~\ref{fig:arch} and~\ref{fig:proposal_plane}).
During a campaign, agent weights and the verification harness remain fixed; only target repository code and a read-only empirical record evolve.
To track moving cross-layer bottlenecks without a rigid central planner, profile-guided steering continuously redirects an elastic pool of short-lived coding agents toward the largest exposed stage shares.
Before editing in isolated git worktrees, workers claim non-overlapping code areas and automatically receive local prior art---past wins, repairable crashes, and scoped failure boundaries---while running fast on-node microprobes to falsify hardware hypotheses before spending 8-GPU benchmark compute.
Because the shared record separates repairable engineering bugs from genuinely falsified mechanisms, independent workers compound partial discoveries across waves---such as a four-agent relay that composed three-stage lockstep FSDP scheduling for a $3.21\times$ actor-update speedup (Section~\ref{sec:case_fsdp})---and shift focus automatically from learner updates to rollout decoding and serving kernels.
Every merged line of target code is agent-authored; human involvement is restricted to cluster operations, contract ratification, and cross-version serving ports (Section~\ref{sec:design_memory}).

\paragraph{A Frozen Verification Substrate.}
To overcome the second obstacle and keep compounding records trustworthy, \SysName{} places a small, \emph{frozen four-gate verification substrate} behind a strict read/write trust boundary.
Only candidate diffs enter the verifier, and only sealed empirical evidence returns to the read-only mirror.
Each gate counters a distinct failure mode of live cluster evaluation: (i)~zero-GPU static safety and contract checks block forbidden edits before allocating GPUs; (ii)~stage decomposition and fixed-denominator, order-balanced same-node benchmarking under conservative small-sample statistics filter out external sandbox drift, order bias, and workload shrinkage; (iii)~evidence-only fidelity review catches timing-winning patches that silently break numerical parity, diversity, or tail contracts; and (iv)~periodic post-merge whole-step verification automatically rolls back multi-patch interactions while preserving the failure trace for downstream recovery.

\paragraph{Contributions.}
Deploying \SysName{} across four 8-GPU training and serving stacks (\texttt{verl}, \texttt{Slime}, \texttt{vLLM}, and \texttt{SGLang}) yields three contributions (Figure~\ref{fig:hero}):
\begin{itemize}
  \item \textbf{End-to-end speedups beyond contemporary RL and serving systems (Sections~\ref{sec:verl}, \ref{sec:quality}, \ref{sec:transfer}):} On \texttt{Qwen3.5-35B-A3B}, \SysName{} accelerates live 262k coding-agent \texttt{verl} by \textbf{2.32$\times$} in same-window paired runs (\textbf{3.09$\times$} across campaign snapshots) and cuts 60-step cumulative training time from \textbf{31.87\,h to 14.61\,h} at comparable SWE-Pro accuracy ($43.49\%$ vs.\ $43.08\%$). On deterministic fixed-replay RL, evolved pure-BF16 \texttt{verl} outperforms default upstream \texttt{verl} by \textbf{1.33$\times$} at two updates per batch (ahead of \texttt{Slime} and \texttt{Miles}) and \textbf{1.64$\times$} at one update per batch, reaching $305.6$\,tok/GPU/s with full recipes (\textbf{1.53$\times$} over upstream with native MTP), and transfers unchanged to speed up dense \texttt{Qwen3.5-9B} math RL by \textbf{1.65$\times$} (and coding RL by $1.06\times$). Across other stacks, \SysName{} accelerates \texttt{Slime} by \textbf{1.40$\times$} in paired whole-step runs, wins \textbf{6/6} matched-topology \texttt{vLLM} workloads, and discovers \texttt{SGLang} optimizations that lift upstream \texttt{SGLang 0.5.23+} by \textbf{$+$15.6\%} on multi-turn SWE-Pro serving throughput.
  \item \textbf{Co-designed compounding architecture and 471-proposal audit (Sections~\ref{sec:design} and \ref{sec:audit}):} A two-plane architecture uniting profile-guided steering, file-scoped prior-art handoffs, diagnostic microprobes, and failure-aware memory with a frozen four-gate verifier. Across \textbf{471 audited proposals}, workers accumulated $7,612$ structured entries and $1,213$ failure warnings ($80\%$+ cross-worker citations with sharp second-half crash drops), while offline replay empirically validates our verification gates and small-sample sequential statistics.
  \item \textbf{Agent-discovered systems mechanisms and transfer boundaries (Sections~\ref{sec:discoveries} and \ref{sec:transfer}):} Three compounding lineages---four-agent three-stage lockstep FSDP scheduling ($3.21\times$ update cut), microprobe-scoped cuBLASLt GEMV cliff resolution ($+2.65\%$ local vs.\ $-8.90\%$ over-generalization), and post-rollback zero-copy weight views ($-3.0\%$ rollout latency)---alongside 65K numerical parity attribution and cross-version negative-transfer analysis.
\end{itemize}

\section{The \SysName{} Architecture: Grounded Compounding over a Frozen Verifier}
\label{sec:design}

\SysName{} unites an asynchronous \emph{exploration and evidence-grounded compounding plane} with a small, \emph{frozen four-gate verification substrate} across a strict read/write trust boundary (Figure~\ref{fig:arch}; full verification loop in Appendix Algorithm~\ref{alg:ratchet}).
Coding agents edit only target repository code inside isolated git worktrees and read sealed empirical history through a whitelisted read-only mirror; only a candidate git diff crosses the trust boundary into the frozen verifier, and only sealed measurements, profiles, and scoped failure records flow back.
Each target training or serving stack plugs in through a thin adapter supplying four definitions: (i)~editable vs.\ frozen repository paths and precision contracts, (ii)~stage decomposition into stack-controlled vs.\ external wait time ($T_{\text{wall}} = T_{\text{ctrl}} + T_{\text{ext}}$) and workload-conservation counters, (iii)~deterministic parity, diversity, or service-level objective (SLO) fidelity checks, and (iv)~an end-to-end integration test (formalized in Section~\ref{sec:design_measure}; module layout in Appendix~\ref{app:provenance}).

\begin{figure}[tbp]
  \centering
  \includegraphics[width=\textwidth]{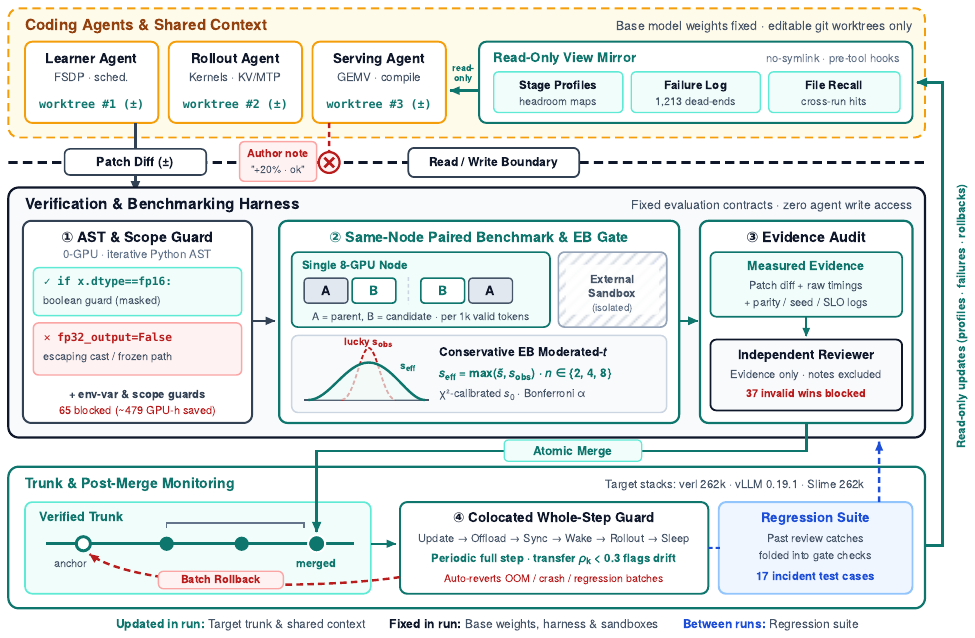}
  \caption{\textbf{System overview of \SysName{}.} Concurrent coding agents synthesize improvements inside isolated git worktrees from read-only empirical records, profiles, and microprobes (top). Only the candidate diff crosses the read/write boundary into the frozen four-gate verification substrate (middle): AST scope guards, same-node paired AB/BA benchmarking with conservative Empirical-Bayes (EB) gating, and evidence-only review. Accepted commits advance trunk under periodic whole-step rollback while sealed wins and failures return strictly as read-only context for subsequent agents (bottom).}
  \label{fig:arch}
\end{figure}

\subsection{Autonomous Exploration and Evidence-Grounded Compounding}
\label{sec:design_memory}

\begin{figure}[htbp]
  \centering
  \includegraphics[width=\textwidth]{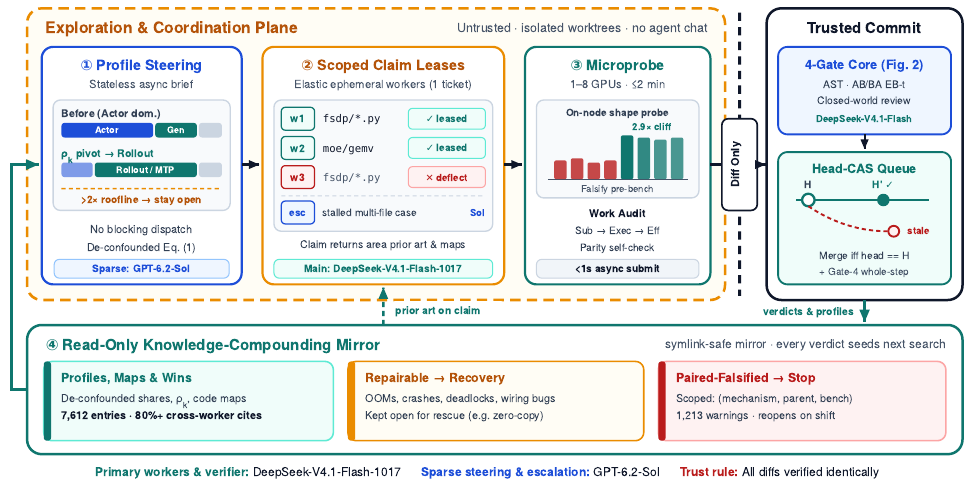}
  \caption{\textbf{Autonomous exploration, coordination, and knowledge-compounding plane of \SysName{}.} Asynchronous profile-guided steering (1) directs an elastic pool of short-lived coding agents coordinating via file-scoped edit leases and shared subsystem maps (2), which run bounded diagnostic microprobes (3) before submitting diffs asynchronously across the trust boundary into the frozen four-gate verifier and serial merge queue. Sealed outcomes return strictly through the read-only mirror (4), separating verified profiles and repairable crashes from scoped falsified attempts.}
  \label{fig:proposal_plane}
\end{figure}

Sustained full-stack optimization requires more than sampling independent diffs against a gate: if concurrent agents collide on the same files, waste 8-GPU benchmarks on untested guesses, or treat every rejection as a permanent dead end, progress stalls after shallow configuration tweaks.
\SysName{} therefore structures its exploration plane around four systems abstractions (Figure~\ref{fig:proposal_plane}) that let agents combine prior systems knowledge, targeted local measurements, and structured empirical histories so later workers can distinguish a \emph{failed experiment} from a \emph{failed idea}, and a \emph{locally valid gain} from a \emph{transferable mechanism}.

\paragraph{Profile-Guided Asynchronous Steering.}
Rather than assigning tasks through a blocking central planner, a stateless strategist runs asynchronously whenever new whole-step profiles land.
Reading de-confounded stage shares and rolling bench-to-whole-step transfer ratios $\rho_k$ (stage decomposition in Eq.~(\ref{eq:decomp}) and transfer ratio $\rho_k$ in Section~\ref{sec:design_measure}), it refreshes a concise one-page strategic brief highlighting top exposed bottlenecks and cross-subsystem gaps---naturally redirecting search from actor updates to rollout generation once actor share shrank.
Two anti-stagnation guards govern this brief: subsystems holding significant step share cannot be closed on inconclusive noise, and no region may be declared hardware-bound while measured latency remains more than $2\times$ above its theoretical roofline.

\paragraph{Asynchronous Scoped Claims and Atomic Trunk Commits.}
A configurable pool of concurrent coding agents runs short, single-ticket sessions inside isolated git worktrees, avoiding long-context degradation and multi-agent chat overhead.
Before editing, each worker acquires an expiring file-scoped lease over a target area and path pattern.
This lease serves two purposes simultaneously: it prevents concurrent workers from colliding on the same files, and it automatically returns area-scoped prior art (past merges, rejections, and shared subsystem maps) so each worker begins with exact local history.
Completed diffs submit asynchronously in under a second---workers release GPU and file leases immediately rather than waiting for verification---while a serial merge queue commits accepted patches only if trunk head still matches the tested parent $H$ (compare-and-swap), superseding stale overlapping commits cleanly.

\paragraph{Discriminating Microprobes and Work Audits.}
Before committing a candidate to expensive 8-GPU paired benchmarking, workers audit \emph{submitted $\to$ executed $\to$ effective} work along the hot path (checking outputs, normalization denominators, gradients, and stateful caches) and execute bounded on-node diagnostic microprobes (1--8 GPUs, $\le 2$\,min on committed \texttt{HEAD}).
Cheap microprobes falsify microarchitectural hypotheses directly on target hardware---such as isolating the single $N{=}1024$ cuBLASLt projection cliff in nine rapid sweeps before entering full serving evaluation (Section~\ref{sec:case_cliff}).

\paragraph{Failure-Aware Evidence Handoffs and Tiered Model Roles.}
Every verdict serves both as a merge decision and as structured memory returning across the read-only mirror (Figure~\ref{fig:proposal_plane}, bottom).
In particular, the ledger separates \emph{repairable engineering failures} (OOMs, crashes, collective deadlocks, and unreachable wiring bugs), which remain open for iterative recovery---allowing a later worker to separate a failed experiment from a failed idea---from \emph{paired-falsified mechanisms}, which record a scoped failure entry tied to the specific mechanism, parent commit, and benchmark so later workers neither repeat disproved generalizations nor permanently seal a direction whose hot-path preconditions later change.
To keep exploration economical without weakening verification, \SysName{} uses a tiered model assignment across the same trust boundary: the parallel coding workforce and the primary isolated evidence reviewer run on a fast coding model (\textbf{DeepSeek-V4.1-Flash-1017}), which authors the large majority of proposals and verified merges across the audited target stacks, whereas \textbf{GPT-6.2-Sol} serves only in sparse, bounded escalation roles---periodic asynchronous strategic synthesis and hard multi-file bottlenecks---whose edits pass through the identical frozen four-gate harness (campaign setup in Table~\ref{tab:campaigns}, Section~\ref{sec:audit}).
Human involvement is strictly bounded: during campaigns, operators handle only (i)~cluster operations (preemption recovery and sandbox uptime) and (ii)~contract ratification when agents propose precision or decoding contract updates---multi-token prediction (MTP, $k{=}3$) and selective routed-expert FP8---held by static checks until parity gates clear (Section~\ref{sec:verl}); outside campaigns, (iii)~cross-version serving ports (Section~\ref{sec:sglang}) and a one-line upstream \texttt{vLLM} multi-turn alignment fix (Appendix~\ref{app:ablation}) were applied manually.

\subsection{Frozen Verification Substrate: De-Confounded Measurement}
\label{sec:design_measure}

Evidence-grounded compounding breaks down if noisy cluster timings, silent workload shrinkage, or contract regressions corrupt the trunk and read-only records inherited by subsequent agents.
Across every deployment, the frozen verification substrate therefore owns four responsibilities: static invariant enforcement (Gate~1), order-balanced same-node sequential benchmarking (Gate~2), evidence-only semantic and fidelity review (Gate~3), and periodic post-merge whole-step rollback (Gate~4).

On live distributed AI infrastructure, end-to-end wall-clock execution time $T_{\text{wall}}(H, t)$ over a measurement window for repository state $H$ partitions into critical-path compute and boundary stages controlled by the target stack plus external wait outside the stack's control:
\begin{equation}
  T_{\text{wall}}(H, t) \;=\; T_{\text{ctrl}}(H, t) \;+\; T_{\text{ext}}(H, t)
  \;=\; \sum_{s \in \mathcal{S}_{\text{ctrl}}} T_s^{\text{exp}}(H, t) \;+\; T_{\text{ext}}(H, t),
  \label{eq:decomp}
\end{equation}
where each $T_s^{\text{exp}}(H, t)$ denotes the disjoint critical-path duration attributed to an adapter-declared stage $s \in \mathcal{S}_{\text{ctrl}}$ under a single attribution rule so controlled stages, waits, and $T_{\text{ext}}(H, t)$ partition $T_{\text{wall}}(H, t)$ without double-counting overlapped work.
In our colocated coding-agent RL deployments (\texttt{verl} and \texttt{Slime}), the adapter instantiates $T_{\text{ctrl}} \equiv T_{\text{non-env}} = T_{\text{actor}} + T_{\text{generation}} + T_{\text{boundary}}$ (with host-side tokenization accounted separately from remote execution) and $T_{\text{ext}} \equiv T_{\text{env}}$ for exposed repository unit-test waits inside a shared external container pool whose latency fluctuates by over $200\%$ across days.
In disaggregated or fully asynchronous RL pipelines, $T_s^{\text{exp}}$ attributes each elapsed critical-path interval to the active bottleneck stage (including critic or reward-model stages when present), while our zero-sandbox math RL and standalone \texttt{vLLM} serving protocols set $T_{\text{ext}} = 0$.
Optimizing raw $T_{\text{wall}}(H, t)$ directly fails for three structural reasons: external pool spikes swamp multi-fold GPU gains, non-stationary cluster thermal or load drift $\delta(t)$ biases sequential A-then-B timings, and a candidate patch $\Delta$ can shrink realized workload volume $N(H \oplus \Delta)$---by skipping zero-advantage tokens, truncating trajectories, or dropping requests---to fabricate spurious speedups.

\SysName{} enforces three mandatory measurement invariants.
First, fixed-work replay stage latency (in ms) is normalized by the frozen baseline count of original valid tokens $N_{\text{orig}} \equiv N(H)$ rather than candidate counts (serving adapters substitute fixed request-batch volume, while free-running whole-step evaluations additionally report token-normalized throughput):
\begin{equation}
  u_s(t) \;=\; \frac{T_s(t)}{N_{\text{orig}} / 1000} \quad\text{(ms per 1k original valid tokens)}.
  \label{eq:accounting}
\end{equation}
During merge gating, the kernel verifies workload parity across every declared workload key and all non-rate numeric counters emitted by parent and candidate (within explicit zero-default tolerances, failing closed if any counter is omitted or diverges), ensuring a narrow key whitelist can never hide halved token counts.
Second, on the standard timing track, every candidate $B = H \oplus \Delta$ is benchmarked back-to-back against its exact parent $A = H$ on the \emph{same} 8-GPU node in balanced order-reversed pairs ($n_{\text{AB}} = n_{\text{BA}} \ge 1$).
For block $b \in \{1,\dots,n\}$, \SysName{} records the log-runtime ratio $d_b = \ln T_b(A) - \ln T_b(B)$; equal-magnitude opposing order bias or symmetric temporal drift in log-time adds $+\delta$ to an \texttt{AB} block and $-\delta$ to its paired \texttt{BA} block, cancelling in the block mean $\bar{d} = \frac{1}{n}\sum_{b=1}^n d_b$.
Third, while $T_{\text{ext}}$ is logged verbatim in end-to-end profiles, stack attribution tracks $T_{\text{ctrl}}$ ($T_{\text{non-env}}$ in coding-agent RL), and a rolling \emph{bench-to-whole-step transfer ratio} over the last $k{=}4$ eligible merges on each instrument, $\rho_k = \sum_{i=1}^k \Delta^{\text{realized}}_i / \max(\varepsilon, \sum_{i=1}^k \Delta^{\text{pred}}_i)$ (both deltas expressed as fractional step-time savings, positive for speedups), flags an instrument as suspect once $k$ samples accumulate and $\rho_k < 0.3$.
In our live \texttt{verl} campaign, $\rho_4$ remained above $1.0$ while actor updates dominated step time, and automatically signaled diminishing whole-step leverage once actor share shrank, guiding workers to shift focus to rollout generation (MTP and selective MoE-FP8).

\subsection{Conservative Empirical-Bayes Sequential Gating}
\label{sec:design_stats}

Full-context multi-GPU benchmarks are expensive: running $n{=}30$ paired repeats per candidate would exhaust cluster budgets, yet standard paired $t$-tests at $n \in \{2, 4\}$ suffer near-zero degrees of freedom ($\text{df} = 1, 3$).
With $n{=}2$, two coincidentally aligned blocks yield an artificially tiny sample variance $s_{\text{obs}}^2 \approx 0$ and explode false positives, whereas modest block-to-block jitter collapses statistical power (for $\text{df}{=}1$, even a one-sided Bonferroni threshold at $\alpha/3$ with $\alpha{=}0.05$ demands $t > 19.08$).

\SysName{} addresses this small-sample regime with a zero-dependency, \emph{Empirical-Bayes (EB) moderated-$t$ sequential gate} adapted from limma variance shrinkage \cite{smyth2004linear} with a one-sided variance floor.
For each benchmark schema, the kernel estimates a historical noise prior $s_0$ from recent scale-compatible proposals (with A/A null calibration fallback; details in Appendix~\ref{app:protocol}).
Given $n$ balanced blocks with sample mean $\bar{d}$ and variance $s_{\text{obs}}^2$, \SysName{} computes the Empirical-Bayes posterior scale $\tilde{s}$ with prior weight $\nu_0{=}4$ and enforces a one-sided conservative variance floor:
\begin{equation}
  \tilde{s}^2 \;=\; \frac{\nu_0 s_0^2 + (n-1)s_{\text{obs}}^2}{\nu_0 + n - 1},
  \qquad
  s_{\text{eff}} \;=\; \max(\tilde{s},\, s_{\text{obs}}),
  \qquad
  \text{df}_{\text{eff}} \;=\; (n-1) + \nu_0 \min\!\left(1,\, \frac{s_0^2}{s_{\text{obs}}^2}\right).
  \label{eq:eb_stats}
\end{equation}
Taking $s_{\text{eff}} = \max(\tilde{s}, s_{\text{obs}})$ (clamping $s_0^2/s_{\text{obs}}^2$ to $1$ when $s_{\text{obs}} = 0$) ensures variance shrinkage never pulls scale estimates below $s_{\text{obs}}$: when two lucky blocks yield $s_{\text{obs}} \ll s_0$, $s_{\text{eff}} = \tilde{s}$ raises the denominator toward the benchmark's empirical noise floor; conversely, when an unstable patch exhibits $s_{\text{obs}} > s_0$, the gate keeps $s_{\text{obs}}$ intact and discounts prior degrees of freedom proportionally.
Because $\text{df}_{\text{eff}}$ is data-dependent, Eq.~(\ref{eq:eb_stats}) serves as an empirical decision rule tested at reachable pre-registered balanced looks $n \in \mathcal{L} \subseteq \{2, 4, 8\}$ against nominal Bonferroni tail thresholds $\alpha_{\text{look}} = \alpha / |\mathcal{L}|$ ($\alpha{=}0.05$).
Non-positive candidates ($\bar{d} \le 0$) are rejected immediately, inconclusive positive candidates request additional blocks up to budget, and memory or stability patches use the same machinery for one-sided non-inferiority testing (Appendix~\ref{app:protocol}).
Section~\ref{sec:audit} empirically validates Eq.~(\ref{eq:eb_stats}) against simpler gating rules across 239 historical multi-block proposals, and Appendix Algorithm~\ref{alg:ratchet} summarizes the complete end-to-end verification and post-merge rollback loop.

\subsection{Failure Modes, Static Guards, and Evidence Isolation}
\label{sec:design_trust}

Treating coding agents as untrusted proposers does not assume malice; under optimization pressure, accidental shortcuts, permissive checks, and unintended side effects produce the same broken patches.
Table~\ref{tab:threat_model} maps the six recurring failure modes observed across our 471 proposals to their enforcement layers inside the compact frozen verification core (module layout in Appendix~\ref{app:provenance}).

\begin{table}[htbp]
  \centering
  \small
  \caption{\textbf{Observed failure modes and enforcement layers in \SysName{}.} Each recurring failure mode across live RL and serving campaigns maps to a concrete check in the frozen harness.}
  \label{tab:threat_model}
  \renewcommand{\arraystretch}{1.14}
  \begin{tabularx}{\textwidth}{>{\raggedright\arraybackslash}p{3.1cm} Y >{\raggedright\arraybackslash}p{3.4cm}}
    \toprule
    \textbf{Failure Mode} & \textbf{Observed Mechanism in Live Campaigns} & \textbf{Primary Enforcement Layer} \\
    \midrule
    Ledger / harness edits & Modifying benchmarks, reading raw run logs, or probing benchmark environment variables & Isolated worktree, read-only mirror, write isolation \\
    \rowcolor{rowtint}
    Precision / scope drift & Sneaking unauthorized precision downgrades or modifying frozen evaluation paths & Gate 1 static AST \& scope guard (0 GPU) \\
    Order bias \& workload shrink & Single-block noise ($84$ order flips) or dropping/truncating tokens to cut raw seconds & Gate 2 order-balanced pairing, workload parity, Eq.~(\ref{eq:eb_stats}) \\
    \rowcolor{rowtint}
    Permissive check scripts & Fast patches passing permissive checks despite gradient-norm drift or collapsed seeds & Gate 3 sealed evidence bundle + isolated reviewer (notes excluded) \\
    Colocated cross-phase OOM & Single-stage replays missing offload memory retention or erased MTP drafter weights & Gate 4 periodic whole-step check + automatic batch rollback \\
    \rowcolor{rowtint}
    Recurring evasion patterns & Misclassified timeout errors or masked infrastructure signals on parity failures & Hardened offline regression suite (Appendix~\ref{app:audit_full}) \\
    \bottomrule
  \end{tabularx}
\end{table}

Three core mechanisms enforce this boundary without slowing down exploration.
First, each worker runs inside an isolated git worktree against a whitelisted read-only mirror exposing only stage profiles, subsystem maps, and sealed verdicts, while blocking writes to the live run state.
Second, Gate~1 applies static AST analysis over modified Python files to reject unauthorized precision downgrades, frozen-path edits, and benchmark-variable access before allocating verification GPUs.
Third, after paired timing, Gate~3 packages only ground-truth artifacts---the candidate diff, raw block timings, statistical summary, deterministic parity/SLO logs, and active invariants---into a sealed evidence directory physically separated from untrusted author notes.
The independent reviewer inspects \emph{only} this measured evidence under a closed-world rubric (requiring every veto or follow-up action to cite sealed evidence or a registered check) and verifies runtime reachability so dead wiring bugs are separated from falsified optimization ideas.
For example, an early \texttt{verl} proposal accelerated actor updates by $20.35\%$ while passing permissive checks, yet hid a $54\%$ relative gradient-norm deviation; inspecting only the sealed measurements and diff, the isolated reviewer blocked the merge.
Across campaigns, each newly discovered failure pattern is distilled into a deterministic check and offline regression test (Appendix~\ref{app:audit_full}), steadily shrinking what requires LLM judgment.

Finally, single-stage benchmarks cannot fully capture multi-phase distributed lifecycles such as colocated RL:
{\small\[
  \text{FSDP Update} \;\to\; \text{Param Offload} \;\to\; \text{Weight Sync} \;\to\; \text{Engine Wake} \;\to\; \text{Multi-Turn Rollout} \;\to\; \text{Sleep}.
\]}
Patches that pass isolated replays can still retain gigabytes of staging buffers across offload, erase speculative drafter weights on sleep/wake, or deadlock 3D-parallel collectives on sparse live microbatches.
Gate~4 therefore runs \emph{after} patches merge onto trunk: periodic whole-step checks run the full loop and auto-revert the offending commit batch to the last verified anchor on any OOM, crash, correctness error, or regression.

\section{Primary Evaluation: Long-Context Coding-Agent RL}
\label{sec:verl}

With the architecture in place, we first evaluate \SysName{} on our most demanding workload: an 8-GPU \texttt{verl} coding-agent RL stack running \textbf{Qwen3.5-35B-A3B} (a hybrid Gated DeltaNet (GDN) plus 256-expert MoE model) at full 262,144-token context with zero truncation.
Before \SysName{} makes its first edit, the frozen starting baseline already incorporates vLLM decode CUDA graphs, aligned Mamba prefix caching, one-step asynchronous (lag-1) partial rollout with stale dropping, 192-way sandbox concurrency, Flash Linear Attention (FLA) autotuning, and incremental gateway tokenization.
Across 297 proposals (Table~\ref{tab:campaigns}), 28 agent-authored patches survived onto trunk.

\subsection{End-to-End Speedups Across Shifting Bottlenecks}
\label{sec:verl_attr}

Table~\ref{tab:verl_attr} and Figure~\ref{fig:hero}c trace the progression from the tuned baseline to the final evolved \texttt{verl} stack.
In same-window order-balanced pairing on identical hardware and input streams, the evolved stack cuts whole-step wall time by \textbf{2.32$\times$} (raising effective throughput from $4.55\text{M}$ to $9.84\text{M}$\,tok/h), non-environment stage time by \textbf{2.47$\times$}, and actor updates by \textbf{5.06$\times$}.
Across longitudinal campaign snapshots, the full evolved stack reaches \textbf{3.09$\times$} whole-step ($1,986.2 \rightarrow 642.0$\,s) and \textbf{3.81$\times$} non-environment speedup, compressing actor updates $5.14\times$ and rollout generation $2.75\times$.

Rather than exhausting gains in a single pass, live stage profiles and rolling transfer ratios automatically steered agent search across three waves as bottlenecks shifted from the learner to rollout generation:
\begin{enumerate}
  \item \textbf{Wave~1: BF16 Kernel and Scheduling Compression.} While actor updates dominated step time, \textbf{25 agent-authored BF16 patches} compressed actor latency nearly fivefold ($928.8 \rightarrow 195.1$\,s) and accelerated non-environment stages by \textbf{2.89$\times$} (whole-step $2.34\times$). These patches spanned the full stack: FlashAttention-3 (FA3) enablement, GPU-resident boundary tensors, 1024-row FP32 LM-head chunking, fused FP32 RMSNorm, folding routing scales ahead of the MoE down-projection GEMM, finer CUDA graph capture schedules, zero-copy GDN weight views, and three-stage lockstep FSDP scheduling.
  \item \textbf{Wave~2: Speculative Decoding (MTP) for Rollouts.} Once learner headroom narrowed, agents turned to rollout decode throughput and engineered native multi-token prediction ($k{=}3$)---co-tuning memory utilization, batched-token caps, and safe drafter snapshot/restore across colocated sleep cycles. After clearing contract ratification, MTP won 8/8 paired multi-phase rollout blocks ($+5.36\%$ end-to-end across wake, rollout, and sleep, $p{=}0.00155$) and accelerated direct rollout generation by $1.33\times$ ($66\%$--$67\%$ acceptance).
  \item \textbf{Wave~3: Selective Routed-Expert MoE-FP8.} To relieve MoE weight bandwidth and KV-cache pressure without risking learner drift, agents quantized \emph{only} inference-side 3D routed-expert GEMMs to blockwise $128{\times}128$ E4M3. This cut per-GPU model memory by $45.8\%$ ($67.1 \rightarrow 36.4$\,GiB) and expanded KV-cache capacity by $+57.8\%$ ($614\text{k} \rightarrow 969\text{k}$ tokens), while keeping Attention, GDN, MoE routers, the LM head, KV cache, the MTP drafter, and the entire FSDP learner in BF16/FP32. Because every weight sync re-quantizes directly from BF16 master weights, rollout precision stays anchored to the BF16 learner (exact loss agreement, relative gradient-norm difference $0.0016$, and $\text{KL}_{\max} \le 0.010$ across 3/3 PPO checks). On the full-context snapshot, step time fell to $642.0$\,s (\textbf{3.09$\times$}; non-environment \textbf{3.81$\times$}).
\end{enumerate}
Finally, an autonomous sticky least-loaded episode router eliminated rollout replica skew ($1.75 \to 1.00$), completing the evolved stack.

\begin{table}[htbp]
  \centering
  \small
  \caption{\textbf{End-to-end 262k \texttt{verl} progression (8-GPU node, Qwen3.5-35B-A3B).} Top rows report cross-time whole-step snapshots across major milestones; the bottom row reports balanced two-block same-window order-reversed pairing on the final evolved stack (mean wall times across blocks with geometric-mean paired speedups; per-block breakdown in Appendix~\ref{app:ablation}). Non-environment time sums actor, generation, and boundary stages.}
  \label{tab:verl_attr}
  \renewcommand{\arraystretch}{1.15}
  \begin{tabularx}{\textwidth}{>{\raggedright\arraybackslash}p{2.9cm} >{\raggedright\arraybackslash}p{2.35cm} Y >{\raggedright\arraybackslash}p{3.6cm}}
    \toprule
    \textbf{System Milestone} & \textbf{Scope / Gate} & \textbf{Key Mechanism Additions} & \textbf{Measured Readings} \\
    \midrule
    Frozen baseline & Tuned BF16 & CUDA graphs, prefix caching, lag-1 rollout, 192 concurrency & Step $1,986.2$\,s; non-env.\ $1,467.2$\,s (actor $928.8$\,s) \\
    + Kernel \& sched. & 25 AI patches (BF16) & FA3, GPU boundaries, LM-head, fused norm, lockstep FSDP, zero-copy views & Actor $195.1$\,s; non-env.\ $507.6$\,s (\textbf{2.89$\times$}); step $848.4$\,s ($2.34\times$) \\
    + Speculative MTP & AI MTP (contract-ratified) & Native $k{=}3$ MTP, drafter sleep/restore guard & Multi-phase 8/8 wins ($+5.36\%$); paired rollout $1.33\times$ (acc.\ $66.4\%$) \\
    \rowcolor{rowtint}
    \textbf{+ Selective MoE-FP8} & \textbf{AI MoE-FP8 (contract-ratified)} & \textbf{Inference routed-expert FP8 only; learner/attn/GDN/KV/drafter BF16} & \textbf{Non-env.\ $385.3$\,s (3.81$\times$); step $642.0$\,s (3.09$\times$); actor 5.14$\times$} \\
    + Sticky episode routing & Final evolved stack & Sticky least-loaded episode routing across rollout replicas & Replica skew $1.75 \to 1.00$ \\
    \midrule
    \textbf{Same-window paired end-to-end} & \textbf{2 order-balanced blocks} & \textbf{Frozen Baseline vs.\ Evolved Stack on identical node \& window} & \textbf{Non-env.\ $1,297.9{\to}526.0$\,s (2.47$\times$); step 2.32$\times$ (2.18$\times$ norm); actor 5.06$\times$} \\
    \bottomrule
  \end{tabularx}
\end{table}

\begin{figure}[htbp]
  \centering
  \includegraphics[width=\textwidth]{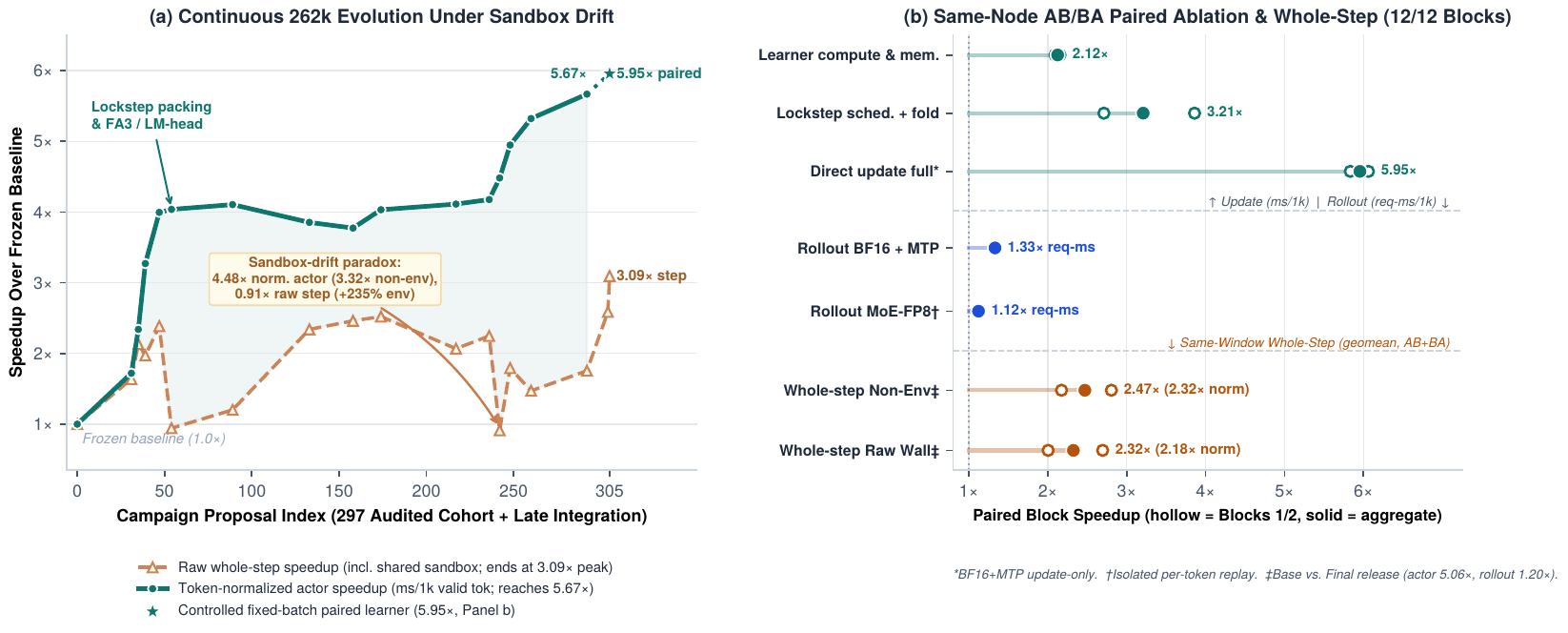}
  \caption{\textbf{Continuous long-context \texttt{verl} evolution under sandbox drift and controlled same-node paired evaluations.} (a) Token-normalized actor-update speedup ($\text{ms/1k}$ valid tokens) across the 297-proposal \texttt{verl} campaign climbs smoothly to $5.67\times$ and connects to the controlled fixed-batch paired learner anchor ($5.95\times$, star), while raw whole-step speedup dips to $0.91\times$ under a $+235\%$ external sandbox spike before reaching its campaign peak of $3.09\times$ ($3.81\times$ non-env). (b) Controlled same-node order-balanced paired ablation (10/10 blocks; aggregate request-ms per 1k tokens for rollout rows) and same-window whole-step pairing (2/2 blocks).}
  \label{fig:verl_breakdown}
\end{figure}

\subsection{Same-Node Paired Ablation, Whole-Step Pairing, and Sandbox Boundary}
\label{sec:verl_ablation}

Cross-time snapshots reflect live campaign behavior, including external sandbox drift (Figure~\ref{fig:verl_breakdown}a).
To separate genuine kernel and scheduling gains from cross-day cluster variance, we conducted two complementary same-node order-balanced evaluations at full context: a five-stage isolated ablation (10/10 blocks complete with runtime activation checks) and the two-block same-window whole-step pairing reported in Table~\ref{tab:verl_attr} (full per-block breakdown in Appendix~\ref{app:ablation}).

Figure~\ref{fig:verl_breakdown}b reports each stage transition in its native protocol alongside end-to-end whole-step measurements.
In \emph{isolated actor-update pairing}, the evolved learner achieves a \textbf{5.95$\times$} speedup ($-83.2\%$ normalized latency), combining standalone gains of \textbf{2.12$\times$} from compute and memory kernels and \textbf{3.21$\times$} from cross-rank lockstep scheduling and zero-advantage folding (Section~\ref{sec:case_fsdp}).
In \emph{isolated rollout replay}, speculative MTP adds \textbf{1.33$\times$} ($66\%$--$67\%$ acceptance) and selective MoE-FP8 adds a further \textbf{1.12$\times$}.
In same-window whole-step pairing, actor compression reaches $5.06\times$ geomean while all four paired executions clear evidence, sandbox cleanup, finite-gradient, and clip-fraction checks (per-block KL diagnostics and an upstream \texttt{vLLM 0.19.1} multi-turn alignment fix appear in Appendix~\ref{app:ablation}).

Finally, Figure~\ref{fig:hero}c and Table~\ref{tab:verl_attr} explain why external environment execution grows from $26\%$ to $40\%$ of step wall time.
Task Docker images and repository \texttt{pytest} suites are scientifically frozen so RL rewards cannot drift; shared container pools add independent tail variance; and the starting baseline already overlapped rollouts via lag-1 scheduling and 192-way concurrency.
Once GPU compute falls nearly fourfold, immutable unit-test execution and shared-pool variance naturally dominate the remaining wall clock.

\subsection{Comparing Against Contemporary RL Frameworks}
\label{sec:verl_frameworks}

Improving over our own starting point is only half the test; the sharper question is how the evolved \texttt{verl} stack compares against contemporary human-engineered RL frameworks when external sandbox noise is removed.
To isolate framework speed cleanly, we evaluate six RL stacks on a deterministic two-batch \textbf{zero-sandbox fixed replay} on \textbf{Qwen3.5-35B-A3B} (256 trajectories, 348 segments, $4.34\text{M}$ valid response tokens across two batches on 8-GPU nodes; Table~\ref{tab:rl_fixed_replay}), plus a zero-search dense \textbf{Qwen3.5-9B} coding-RL transfer check on the identical workload.
Our primary metric is two-batch aggregate throughput---total valid response tokens divided by total 8-GPU seconds spanning generation, actor updates, and final weight sync (excluding initial model load; second-batch throughput is shown alongside as a steady-state diagnostic, while an isolated single-batch learner check confirms a $5.19\times$ internal learner speedup, $781.6 \to 150.6$\,s).
We separate comparisons strictly by precision regime and optimizer update schedule (Table~\ref{tab:rl_fixed_replay}; stack configurations in Appendix~\ref{app:provenance}).
Three clear findings emerge:
\begin{itemize}
  \item \textbf{Pure BF16 leadership across both update schedules:} At matched pure BF16 without speculative decoding, evolved \texttt{verl} reaches \textbf{230.6\,tok/GPU/s} at two updates per batch---\textbf{1.33$\times$} faster than default upstream \texttt{verl} ($175.3$) in same-node order-balanced pairing and ahead of \texttt{Slime} ($174.7$), \texttt{Miles v0.2.0} ($151.3$), and official \texttt{verl} Megatron+\texttt{vLLM} ($137.3$). At one update per batch on the same node, evolved pure-BF16 \texttt{verl} widens its lead to \textbf{1.64$\times$} (\textbf{276.3} vs.\ $168.6$\,tok/GPU/s; $1.66\times$ second-batch diagnostic).
  \item \textbf{Full evolved recipe vs.\ upstream native MTP:} Enabling rollout-only MoE-FP8 and BF16 MTP while keeping the learner in BF16 pushes evolved \texttt{verl}+\texttt{vLLM} to \textbf{305.6\,tok/GPU/s}---\textbf{1.53$\times$} faster than default upstream \texttt{verl}+\texttt{SGLang} with native EAGLE speculative decoding ($199.9$\,tok/GPU/s; $1.70\times$ on the second batch).
  \item \textbf{Zero-search transfer to dense \texttt{Qwen3.5-9B}:} Running the 35B-evolved pure-BF16 stack unchanged on dense \texttt{Qwen3.5-9B} still outperforms default upstream \texttt{verl} by \textbf{1.06$\times$} overall (\textbf{1.17$\times$} on the second batch), demonstrating that learner and scheduling improvements carry across model architectures.
\end{itemize}
Independent multi-run replicates confirm tight reproducibility across runs (evolved CV $0.26\%$).
All one-update comparisons are same-node single-run evaluations ($n{=}1$ per arm, with second-batch throughput shown alongside to control for batch-1 Triton/FLA compilation); default upstream \texttt{verl} initializes FA2 actor attention while our evolved stack includes Wave-1 FA3 enablement, and separate multi-run replicates with evolved actor attention set to FA2 confirm consistent speedups ($n{=}2$ pure BF16: $260.3$ vs.\ $168.8$\,tok/GPU/s, $1.54\times$; $n{=}4$ full recipe: $286.0$ vs.\ $183.7$\,tok/GPU/s, $1.56\times$, CV $0.26\%$).

\begin{table}[htbp]
  \centering
  \footnotesize
  \caption{\textbf{Zero-sandbox fixed-replay RL comparison across precision regimes and update schedules (8-GPU nodes, 2 batches = 256 trajectories, 4,344,097 valid tokens).} Primary metric is full two-batch throughput (valid tokens $\div$ total GPU-seconds including final weight sync); second-batch throughput (2,166,670 tokens) is shown alongside as a steady-state diagnostic. Precision regimes and update schedules are strictly separated (\texttt{Slime} matches update count with differing per-update sample partitioning; supplementary two-update references: \texttt{Miles v0.2.0} at CP${=}4$ reaches $151.3$\,tok/GPU/s and official \texttt{verl} Megatron+\texttt{vLLM 0.35.0} at $1{\times}$TP8 averages $137.3$\,tok/GPU/s; full recipes compare $8{\times}$TP1 rollout-only MoE-FP8 vs.\ $4{\times}$TP2 BF16).}
  \label{tab:rl_fixed_replay}
  \renewcommand{\arraystretch}{1.14}
  \setlength{\tabcolsep}{3.4pt}
  \begin{tabularx}{\textwidth}{lcrrY}
    \toprule
    \textbf{System / Framework} & \textbf{$n$} & \textbf{2-Batch (s / tok/GPU/s)} & \textbf{2nd Batch} & \textbf{Scope} \\
    \midrule
    \multicolumn{5}{l}{\textbf{35B-A3B Pure BF16 (No MTP), 2 Optimizer Updates / 128 Episodes}} \\
    \midrule
    \rowcolor{rowtint}
    \textbf{Evolved \texttt{verl} (pure BF16)} & \textbf{3} & \textbf{2,354.6 / 230.6} & \textbf{1,075.4 / 251.9} & \textbf{2 paired blocks + 1 repeat} \\
    Upstream \texttt{verl} FSDP2+\texttt{SGLang} & 2 & 3,098.0 / 175.3 & 1,418.2 / 191.0 & Order-balanced pairing: \textbf{1.33$\times$} GM \\
    Independent \texttt{Slime} (Megatron+\texttt{SGLang}) & 1 & 3,109.0 / 174.7 & 1,521.0 / 178.1 & Separate node; sample partition differs \\
    \midrule
    \multicolumn{5}{l}{\textbf{35B-A3B Pure BF16 (No MTP), 1 Optimizer Update / 128 Episodes (Same-Precision Control)}} \\
    \midrule
    \rowcolor{rowtint}
    \textbf{Evolved \texttt{verl} (pure BF16)} & \textbf{1} & \textbf{1,965.4 / 276.3} & \textbf{852.5 / 317.7} & \textbf{Same node; 1.64$\times$ (1.66$\times$ 2nd batch)} \\
    Upstream \texttt{verl} FSDP2+\texttt{SGLang} & 1 & 3,221.4 / 168.6 & 1,411.1 / 191.9 & Default upstream configuration \\
    \midrule
    \multicolumn{5}{l}{\textbf{35B-A3B Full Recipes, 1 Optimizer Update / 128 Episodes}} \\
    \midrule
    Upstream \texttt{verl}+\texttt{SGLang} (BF16 + EAGLE MTP) & 1 & 2,716.8 / 199.9 & 1,308.7 / 207.0 & Default upstream with native MTP \\
    \rowcolor{rowtint}
    \textbf{Evolved \texttt{verl}+\texttt{vLLM} (MoE-FP8 + MTP)} & \textbf{1} & \textbf{1,776.9 / 305.6} & \textbf{770.1 / 351.7} & \textbf{Same node; 1.53$\times$ (1.70$\times$ 2nd batch)} \\
    \midrule
    \multicolumn{5}{l}{\textbf{Dense 9B Pure BF16 (No MTP), 1 Optimizer Update / 128 Episodes (Zero-Search Transfer)}} \\
    \midrule
    \rowcolor{rowtint}
    \textbf{Evolved \texttt{verl} (pure BF16, unchanged)} & \textbf{1} & \textbf{2,025.3 / 268.1} & \textbf{881.3 / 307.3} & \textbf{Same node; 1.06$\times$ (1.17$\times$ 2nd batch)} \\
    Upstream \texttt{verl} FSDP2+\texttt{SGLang} & 1 & 2,147.9 / 252.8 & 1,033.0 / 262.2 & Default upstream configuration \\
    \bottomrule
  \end{tabularx}
\end{table}

\section{Grounded Compounding in Action}
\label{sec:discoveries}

\begin{figure}[htbp]
  \centering
  \includegraphics[width=\textwidth]{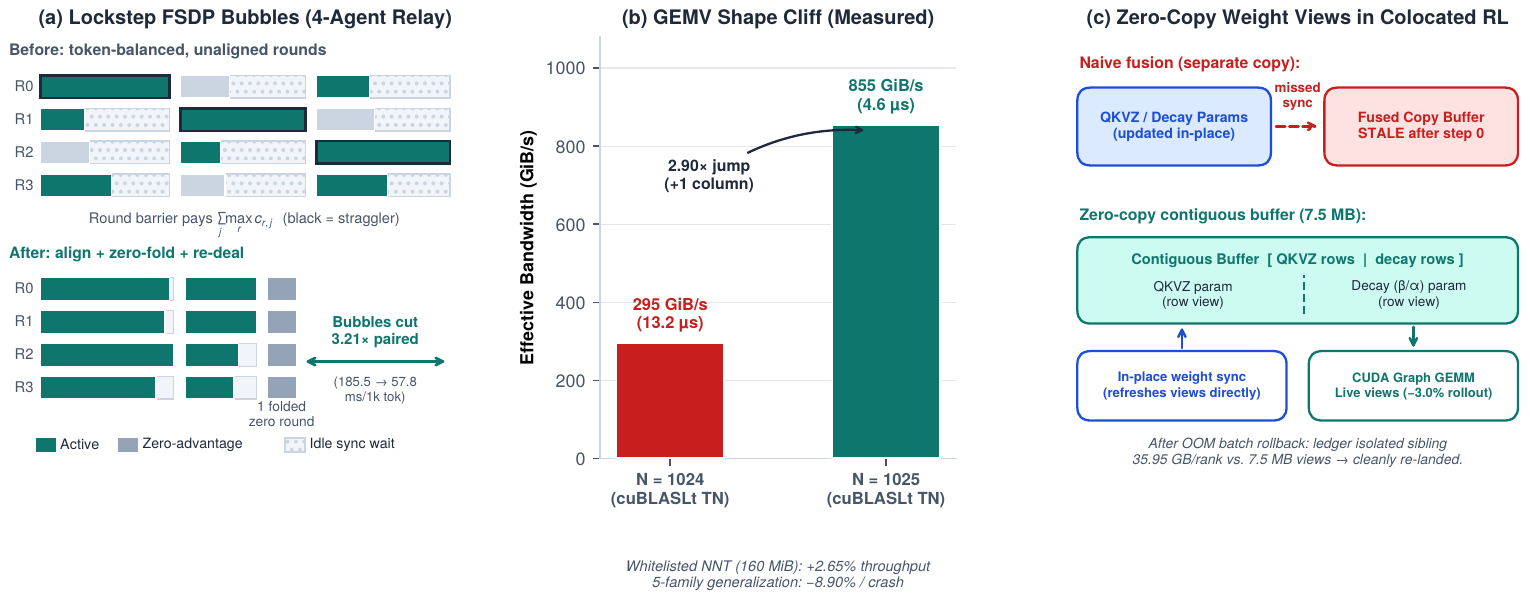}
  \caption{\textbf{Autonomous patches cut lockstep FSDP update latency $3.21\times$, exposed a $2.90\times$ GEMV shape cliff, and recovered a $-3.0\%$ zero-copy rollout fusion after batch rollback.} (a) Illustrative four-rank schedule showing how lockstep FSDP barriers pay $\sum_j \max_r c_{r,j}$ even when per-rank token totals match; aligning, folding zero-advantage segments, and re-dealing active work cuts paired update latency $3.21\times$. (b) Measured cuBLASLt bandwidth cliff between adjacent general matrix-vector multiplication (GEMV) widths $N{=}1024$ and $N{=}1025$ (both under default transpose-layout \texttt{TN}; a whitelisted transposed-weight \texttt{NNT} kernel recovers the cliff). (c) Zero-copy contiguous weight views keep fused projections automatically synchronized across colocated RL weight updates.}
  \label{fig:mechanisms}
\end{figure}

The previous section showed \emph{how much} \SysName{} accelerates long-context RL; we now zoom in on \emph{how} autonomous agents actually produced those leaps rather than stalling after routine tuning.
In live campaigns, coding agents close remaining baseline configuration gaps first (enabling FA3, expanding CUDA graph schedules, tuning chunk sizes) before tackling deeper stack- and hardware-specific bottlenecks through grounded compounding (Section~\ref{sec:design_memory}).
Below we trace three representative cases (Figure~\ref{fig:mechanisms}) illustrating three complementary mechanisms: relaying partial discoveries across four workers into a $3.21\times$ distributed scheduler, separating a locally valid kernel speedup from a failing generalization, and rescuing a valid optimization from a batched rollback.
Two additional cases (compiler de-fusion under piecewise tracing and multi-turn tokenization on \texttt{Slime}) appear in Section~\ref{sec:transfer} (with compiler de-fusion detailed in Appendix~\ref{app:extra_cases}), and five full proposal lifecycles appear in Appendix~\ref{app:lifecycles}.

\subsection{The Slowest Rank Sets the Price of Every Round}
\label{sec:case_fsdp}

Pretraining pipelines balance total tokens per GPU ($\max_r \sum_j c_{r,j}$), and dynamic-sampling RL pipelines such as DAPO filter out zero-advantage groups by resampling, which alters the training data distribution.
Under non-packed, fixed-denominator long-context FSDP training, neither recipe suffices.
Because every FSDP backward round synchronizes gradients across all eight ranks, the wall clock of a step is governed not by each rank's total tokens, but by the sum of per-round stragglers, $\sum_j \max_r c_{r,j}$ (Figure~\ref{fig:mechanisms}a).
When an early worker swapped zero-advantage segments locally for a minimal 4-token dummy input without changing round structure, update latency dropped by only $12.2\%$ ($590.0 \rightarrow 518.2$\,s): skipping work on fast ranks left the slowest rank in each lockstep round unchanged.

Across a four-agent handoff through the read-only verdict mirror without web search, \SysName{} workers composed three scheduling transformations inside the segmented learner while keeping the global loss denominator $N_{\text{orig}}$ fixed (Algorithm~\ref{alg:lockstep}).
First, \emph{longest-first per-round alignment} ($-29.8\%$, $772.1 \rightarrow 541.9$\,s) sorts segments so heavy sequences co-execute across ranks in the same round with zero skipping and bit-exact loss.
Second, \emph{zero-advantage slot folding} ($-39.6\%$, $520.9 \rightarrow 314.4$\,s) removes scattered zero-advantage dummy slots from the lockstep plan while preserving $N_{\text{orig}}$.
Third, \emph{cross-rank active segment re-dealing} ($-21.7\%$, $320.5 \rightarrow 251.1$\,s) gathers active segments across all $W$ ranks, sorts globally longest-first, and deals them round-robin over $\lceil |\mathcal{S}_{\text{act}}| / W \rceil$ rounds.

\begin{algorithm}[htbp]
\caption{AI-Discovered Three-Stage Lockstep FSDP Scheduler}
\label{alg:lockstep}
\small
\begin{algorithmic}[1]
\Require Per-rank causal segments $\{\mathcal{S}_r\}_{r=0}^{W-1}$, token advantages $A_t$, global original valid token count $N_{\text{orig}}$, weights $(\beta_{\text{KL}}, \beta_{\text{ent}})$
\State $\mathcal{S}_r \gets \textsc{SortDescendingByLength}(\mathcal{S}_r)$ \Comment{Stage 1: align stragglers (exact for all $\beta_{\text{KL}}, \beta_{\text{ent}}$)}
\If{$\beta_{\text{KL}} = 0 \land \beta_{\text{ent}} = 0$} \Comment{Precondition: zero-advantage tokens have bitwise-zero gradient}
  \State $\mathcal{S}_r^{\text{act}} \gets \{s \in \mathcal{S}_r : \exists\, t \in s,\; A_t \neq 0\}$ \Comment{Stage 2: fold zero-advantage dummy rounds}
  \State $\mathcal{S}_{\text{global}} \gets \textsc{SortDescendingByLength}(\textsc{AllGather}(\mathcal{S}_r^{\text{act}}))$
  \State $R \gets \max(1, \lceil |\mathcal{S}_{\text{global}}| / W \rceil)$ \Comment{Stage 3: compress rounds to $\max(1, \lceil \sum_r |\mathcal{S}_r^{\text{act}}| / W \rceil)$}
  \State $\mathcal{P}_r \gets [\,\mathcal{S}_{\text{global}}[j \cdot W + r] \text{ if } j \cdot W + r < |\mathcal{S}_{\text{global}}| \text{ else } \textsc{Dummy4TokenSeg}() \;\text{for } j \in [0, R)\,]$
\Else
  \State $\mathcal{P}_r \gets \textsc{PadToMaxRankLength}(\mathcal{S}_r, \textsc{Dummy4TokenSeg}())$ \Comment{Exact fallback (zero-loss-masked dummy)}
\EndIf
\For{$j = 0 \dots |\mathcal{P}_r| - 1$}
  \State $\nabla \theta \gets \nabla \theta + \textsc{FSDPForwardBackward}(\mathcal{P}_r[j]) / N_{\text{orig}}$ \Comment{Fixed global denominator $N_{\text{orig}}$ unchanged}
\EndFor
\end{algorithmic}
\end{algorithm}

In our same-node paired ablation (identical original valid tokens), the combined scheduler reduced update latency from $185.50$ to $57.82$\,ms per thousand tokens (\textbf{3.21$\times$}; individual paired blocks $3.86\times$ and $2.71\times$).
\emph{Contract boundary:} folding and re-dealing require $\beta_{\text{KL}} = \beta_{\text{ent}} = 0$ so zero-advantage tokens contribute strictly zero gradient; when $\beta_{\text{KL}} > 0$ or $\beta_{\text{ent}} > 0$, Stage~1 alignment ($-29.8\%$) remains exact via the explicit fallback branch.

\subsection{One Extra Column Changes the Kernel}
\label{sec:case_cliff}

On standalone \texttt{vLLM} serving for Qwen3.5-35B-A3B, a worker used nine bounded diagnostic microprobes (Section~\ref{sec:design_memory}) and uncovered a sharp hardware dispatch anomaly on the MoE shared-expert gate/up projection (\texttt{shared\_expert.gate\_up\_proj}).
At $N{=}1024$, cuBLASLt's default transpose-layout (\texttt{TN}) general matrix-vector multiplication (GEMV) kernel achieved only \textbf{295\,GiB/s} ($13.24\,\mu\text{s}$), whereas adding a single column ($N{=}1025$) jumped effective bandwidth $2.90\times$ to \textbf{855\,GiB/s} ($4.58\,\mu\text{s}$; Figure~\ref{fig:mechanisms}b).
Padding or concatenating weights introduced numerical drift and was discarded.
Instead, the worker retained a transposed weight view exclusively for that projection at small batch sizes ($M \le 4$, costing $160$\,MB per replica) to dispatch a bit-exact transposed-weight (\texttt{NNT}) kernel.

\begin{table}[htbp]
  \centering
  \small
  \caption{\textbf{Whitelisted GEMV shape-cliff fix vs.\ failed blind generalization across GEMV families on \texttt{vLLM}.} The exact same bit-exact transpose mechanism wins when scoped to the $N{=}1024$ cliff and fails when generalized without per-layer measurement.}
  \label{tab:shape_cliff}
  \renewcommand{\arraystretch}{1.14}
  \begin{tabularx}{\textwidth}{>{\raggedright\arraybackslash}p{4.75cm} >{\raggedright\arraybackslash}p{2.65cm} >{\raggedright\arraybackslash}p{2.85cm} Y}
    \toprule
    \textbf{Candidate Scope} & \textbf{Microkernel / Cost} & \textbf{Paired End-to-End Effect} & \textbf{Verification Verdict} \\
    \midrule
    \rowcolor{rowtint}
    Whitelisted projection (\texttt{shared\_expert.gate\_up\_proj}, $M{\le}4$) & $1.96$--$2.49\times$ ($160$\,MB/replica) & \textbf{$+2.65\%$ throughput} & \textbf{Merged} (bit-exact parity) \\
    Generalized to 5 additional GEMV families (variant A) & Extra transpose views & $-8.90\%$ regression & \textbf{Rejected} (Gate 2 paired stats) \\
    Generalized to 5 additional GEMV families (variant B) & Startup layout error & Startup crash & \textbf{Rejected} (Gate 2 crash guard) \\
    \bottomrule
  \end{tabularx}
\end{table}

Table~\ref{tab:shape_cliff} illustrates a central principle of evidence-grounded compounding---distinguishing a locally valid gain from one that transfers: scoping the transposed view strictly to the measured $N{=}1024$ cliff delivered a bit-exact $+2.65\%$ end-to-end gain, whereas two attempts to generalize it across five additional GEMV families regressed throughput ($-8.90\%$) or crashed and were rejected with scoped boundary entries in the shared ledger.

\subsection{Recovering Valid Kernel Gains After a Batch Rollback}
\label{sec:case_zerocopy}

In colocated RL, rollout weights refresh in place after every policy update.
Naive fusion of the linear-attention query-key-value-gate (\texttt{QKVZ}) and recurrent-decay ($\beta$/$\alpha$) projections copied parameters into a fused matrix that silently went stale on step~1 (producing large logprob drift) or broke CUDA graph capture.
After two rejected attempts, a worker allocated a single contiguous weight buffer and pointed the original parameter tensors to zero-copy row views (Figure~\ref{fig:mechanisms}c), so in-place weight synchronization refreshed the fused GEMM transparently at every step for only $7.5$\,MB of metadata overhead.

Shortly after merging alongside two other patches, Gate~4's periodic whole-step check hit a \texttt{CUDA} out-of-memory failure during colocated engine wake-up, and \SysName{} automatically reverted the entire three-patch batch.
Rather than abandoning the kernel work---reflecting \SysName{}'s separation between repairable engineering crashes and falsified mechanisms (Section~\ref{sec:design_memory})---a different worker audited the rollback ledger and separated each patch's memory footprint: the zero-copy rollout kernels added only $7.5$\,MB, whereas a sibling optimizer-offload patch had retained $35.95$\,GB per rank of GPU staging buffers past phase offload.
Stripping the offending offload patch allowed the zero-copy fusion to re-land cleanly, reducing paired rollout latency by $3.0\%$ and passing subsequent whole-step checks without error.

\section{Learning Quality Over Extended Training}
\label{sec:quality}

Small numerical discrepancies can accumulate over many policy updates even when individual steps pass the verifier.
We therefore compare the frozen baseline and the evolved stack at the same update count, tracking both training reward and performance on held-out tasks (Table~\ref{tab:quality}).

\begin{table}[htbp]
  \centering
  \small
  \caption{\textbf{Learning outcomes at matched update counts.} Coding scores average four evaluations of each step-60 checkpoint on all 730 SWE-Pro tasks. Math scores average 64 responses per problem across three benchmarks at step~200. Speedups use cumulative step time for coding and mean step time for math.}
  \label{tab:quality}
  \setlength{\tabcolsep}{7pt}
  \renewcommand{\arraystretch}{1.15}
  \begin{tabularx}{\textwidth}{l r Y r r r}
    \toprule
    \textbf{Training run} & \textbf{Steps} & \textbf{Evaluation} & \textbf{Baseline} & \textbf{Evolved} & \textbf{Speedup} \\
    \midrule
    35B-A3B coding & 60 & SWE-Pro & $43.08\%$ & $43.49\%$ & \textbf{2.18$\times$} \\
    \rowcolor{rowtint}
    9B dense math & 200 & Macro Avg@64 & $75.40\%$ & $75.36\%$ & \textbf{1.65$\times$} \\
    \bottomrule
  \end{tabularx}
\end{table}

\subsection{Multi-Turn Coding-Agent RL}
\label{sec:quality_coding}

We train \textbf{Qwen3.5-35B-A3B} on \texttt{SWE-Smith} from the same initialization and compare both systems at step~60.
The evolved run uses speculative decoding (MTP, $k{=}3$), selective FP8 for routed experts during rollout, and the multi-turn alignment fix in \texttt{vLLM}. The learner retains BF16/FP32 precision (Appendix~\ref{app:ablation}).

\begin{figure}[htbp]
  \centering
  \includegraphics[width=\textwidth]{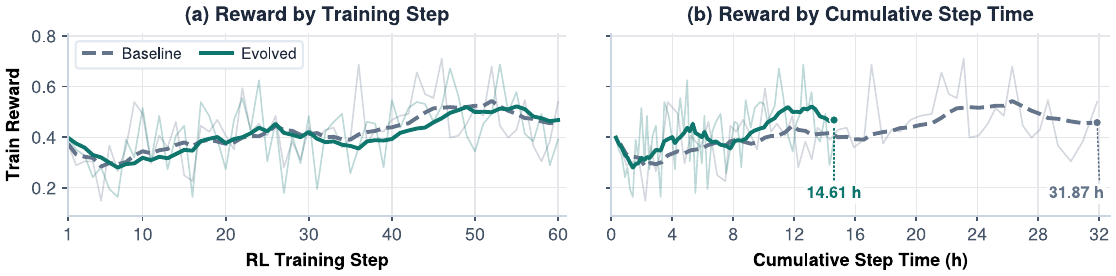}
  \caption{\textbf{Training reward over 60 coding-agent RL updates.} Both panels show the same two runs, one per system, by (a) update number and (b) cumulative time spent in the retained updates. Thin lines show the mean reward of 128 episodes per update. Heavy lines average the latest ten updates, using all available updates at the start. Dots in (b) mark step~60.}
  \label{fig:coding35b_reward}
\end{figure}

Cumulative step time falls from \textbf{31.87\,h to 14.61\,h} ($2.18\times$).
We count each update retained in the checkpoint history once, including stalls within the step. We exclude setup, queueing, discarded attempts, and separate saves and exports.
The runs sample different trajectories ($152.58$M baseline vs.\ $138.97$M evolved valid response tokens). Normalizing by token count gives a $1.99\times$ throughput gain (Appendix~\ref{app:eval_protocols}).

Figure~\ref{fig:coding35b_reward} traces training reward by update and by cumulative step time.
At step~60, the baseline and evolved checkpoints achieve comparable SWE-Pro scores ($43.08\%$ and $43.49\%$, respectively), up from $33.32\%$ at initialization.
Each score averages four evaluations of a single checkpoint, so these comparisons do not capture variation across training seeds.

\subsection{Cross-Domain Control on Math RL with a Dense Model}
\label{sec:quality_math}

\begin{figure}[htbp]
  \centering
  \includegraphics[width=\textwidth]{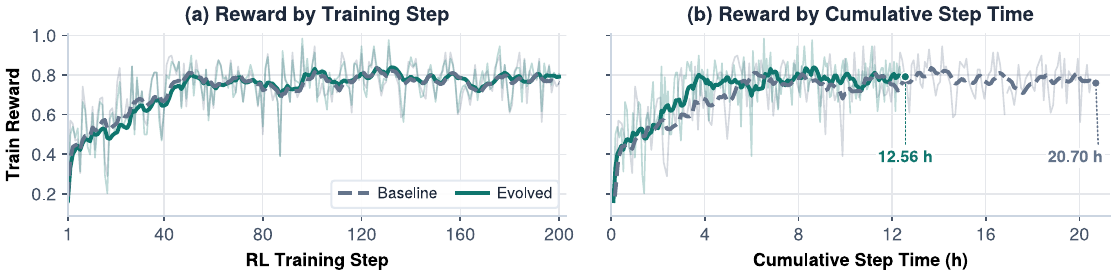}
  \caption{\textbf{Training reward over 200 math RL updates.} Panels show reward by (a) training step and (b) cumulative time for updates timed in both runs. Lines follow the conventions of Figure~\ref{fig:coding35b_reward}.}
  \label{fig:math9b}
\end{figure}

We train \textbf{Qwen3.5-9B} for 200 GRPO updates on \texttt{DAPO-Math-17k} with each system, using eight GPUs, a 32k response limit, and identical training hyperparameters.
We reuse the evolved stack without further search. MTP ($k{=}3$) remains active, while routed-expert FP8 does not apply to this dense model.
The evolved stack reduces mean step time from $374.53$ to $227.28$\,s (\textbf{1.65$\times$}).
Both runs show a rapid rise in reward over the first 50 updates and similar trajectories thereafter (Figure~\ref{fig:math9b}).
At step~200, the two systems differ by just two correct responses out of 5,760 across three math benchmarks (Appendix~\ref{app:eval_protocols}, Table~\ref{tab:math9b_scores}).

\section{Cross-Stack Autonomous Evolution and Transfer Boundaries}
\label{sec:transfer}

Having established end-to-end RL speedups, underlying mechanisms, and long-horizon learning quality on \texttt{verl}, we next ask whether \SysName{} generalizes across fundamentally different training and serving codebases.
We deployed the unchanged framework across three additional \texttt{Qwen3.5-35B-A3B} stacks: standalone \texttt{vLLM 0.19.1} serving (142 proposals), standalone \texttt{SGLang} pure-BF16 serving (evolved on \texttt{SGLang 0.5.12} and transferred onto frozen upstream \texttt{SGLang 0.5.23+}), and \texttt{Slime} multi-turn coding RL pairing Megatron-LM with \texttt{SGLang} (146 proposals, 10 merges).

\subsection{Standalone \texttt{vLLM} Serving and 65K Numerical Parity Attribution}
\label{sec:vllm}

On mature stock \texttt{vLLM}, steady-state serving gains came from three landed optimizations (plus a fourth cold-start persistent-cache merge; Table~\ref{tab:campaigns}): two agent-authored kernel patches (axis-corrected MoE Triton tiles, $+1.18\%$ paired; and the $N{=}1024$ cuBLASLt GEMV fix from Section~\ref{sec:case_cliff}, $+2.65\%$ paired) and a piecewise compilation bundle ($+12.90\%$ paired).
That bundle combines an AI-authored opaque PyTorch custom-operator wrapper for \texttt{GemmaRMSNorm} (preventing a compile-time fallback that silently de-fused $\sim$81 norms into $\sim$800 eager ops; Appendix~\ref{app:extra_cases}) with an upstream FLA tracing backport and piecewise compilation configuration.
Together, these changes lifted warm steady-state throughput by \textbf{1.214$\times$} ($1,772.6 \rightarrow 2,152.4$\,tok/s; $1.194\times$ paired), cutting prefill time $2.36\times$ and median (p50) time-to-first-token (TTFT) at concurrency $C{=}1$ by $3.03\times$.

\begin{figure}[htbp]
  \centering
  \includegraphics[width=\textwidth]{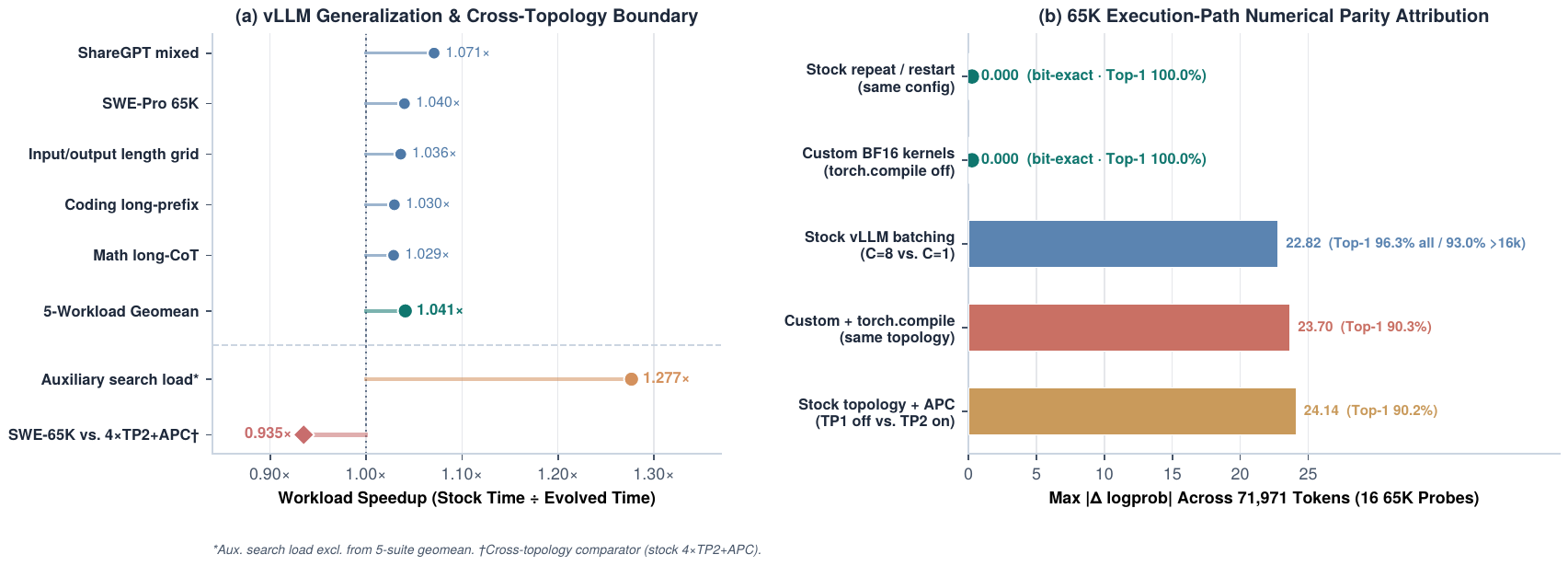}
  \caption{\textbf{On mature \texttt{vLLM}, \SysName{} wins 6/6 matched-topology workloads and isolates 65K logprob drift to batching, topology/APC, and compilation rather than custom kernels.} (a) Matched-topology ($8{\times}$TP1, APC-off) workload speedups (stock time $\div$ evolved time) after prefix-cache resets alongside the cross-topology $4{\times}$TP2+APC comparator (where APC-on favors shared-prefix SWE-65K while our patches still gain $+4.0\%$ over matched APC-off; \texttt{Math long-CoT} uses chain-of-thought prompts). (b) Maximum absolute logprob difference and top-1 agreement across 16 teacher-forced 65K probes (71,971 tokens, BF16).}
  \label{fig:serving}
\end{figure}

To test external generalization cleanly, we evaluated five public serving workloads plus the auxiliary search workload with explicit prefix-cache resets between concurrency tiers (preventing cross-tier cache carryover; five-workload serving matrix in Appendix~\ref{app:extra_cases}).
Under matched eight single-GPU replicas ($8{\times}$TP1, tensor parallelism TP${=}1$, automatic prefix caching (APC) disabled; Figure~\ref{fig:serving}a), the evolved configuration won \textbf{5/5 standard workloads} ($1.029\times$--$1.071\times$, geomean \textbf{1.041$\times$}) and \textbf{1.277$\times$} on the auxiliary search workload.
Even against an unmatched cross-topology baseline running four two-GPU replicas ($4{\times}$TP2) with APC enabled, the evolved $8{\times}$TP1 (APC-off) stack still leads overall (\textbf{1.018$\times$}), while recovering $+4.0\%$ over matched APC-off stock \texttt{vLLM} on shared-prefix 65K \texttt{SWE-Pro} (full timing matrix in Appendix Table~\ref{tab:serving_full}).

\paragraph{Execution-Path Numerical Parity at 65K Context.}
Infrastructure teams often treat batch concurrency, tensor/data parallelism (TP/DP) topology, prefix caching, and compilation as semantics-invariant switches once BF16 weights match.
Testing 16 fixed-token teacher-forced 65K \texttt{SWE-Pro} probes (71,971 tokens total, Figure~\ref{fig:serving}b) reveals a sharper picture.
Within a single stock \texttt{vLLM} configuration, repeated runs are bit-exact ($0.000000$).
Disabling \texttt{torch.compile} while keeping our custom MoE and GEMV BF16 kernels is also \textbf{bit-exact (\texttt{0.000000}, 100.0\% top-1 match)} across all 16 probes.
By contrast, raising concurrency from $C{=}1$ to $C{=}8$ on \emph{unmodified stock} \texttt{vLLM} produces $\max|\Delta\text{logprob}| = 22.82$ ($96.3\%$ overall top-1 agreement; $93.03\%$ on long-history tokens $>16$k).
Jointly switching topology and prefix caching produces $24.14$ ($90.18\%$ overall top-1; $88.91\%$ shared-prefix), and enabling \texttt{torch.compile} in the evolved stack stays within the same divergence envelope ($23.70$, $90.34\%$ top-1) as stock \texttt{vLLM}'s own concurrency and topology switches ($22.82$--$24.14$).

\subsection{Standalone \texttt{SGLang} Serving: Cross-Version Transfer and Independent Evaluation}
\label{sec:sglang}

To test which agent-discovered serving optimizations transfer across engine releases---and where version-specific assumptions break---we separate three clean stages: (i)~autonomous agent evolution on \texttt{SGLang 0.5.12}, (ii)~porting five non-conflicting discoveries (GDN packed-decode kernel retiling $B_V{=}32{\to}4$, decode GEMV, MoE TP2 kernels, a measured Triton MoE tile bank, and session-sticky routing) 11 releases forward onto frozen upstream \texttt{SGLang 0.5.23+} (\texttt{main}, Dec.\ 2026; exact commit hashes in Appendix~\ref{app:provenance}), and (iii)~independent evaluation on 8-GPU ($4{\times}$TP2, pure BF16) hardware across two strictly separate replay protocols: a \emph{realistic six-turn \texttt{SWE-Pro} replay} (Table~\ref{tab:sglang_sixturn}) and a \emph{192-request mixed-workload suite} (Tables~\ref{tab:sglang_serving}--\ref{tab:sglang_ablation_screen}).

\paragraph{Realistic Six-Turn Multi-Turn Replay (Primary Serving Evaluation).}
To reflect realistic agentic session lengths and prefix dynamics, we construct a fixed six-turn sequential replay from 96 real \texttt{SWE-Pro} sessions across 14 tasks (576 timed turns preceded by 91 prefix-setup turns; mean input $66.6$\,k tokens, max $154.1$\,k, $188.5$\,k timed output tokens per concurrency tier).
We evaluate concurrency ceilings \texttt{C16}, \texttt{C32}, and \texttt{C64} under equal-weight geometric-mean throughput (Table~\ref{tab:sglang_sixturn}):
\begin{enumerate}
  \item \textbf{End-to-End vs.\ Tuned \texttt{SGLang 0.5.23+}:} In dual-order pairing on the native endpoint, the five-patch port with session routing increases net throughput by \textbf{$+$15.6\%} ($+14.0\%$ including prior setup turns), peaking at $+27.5\%$ at \texttt{C32}.
  \item \textbf{Routing vs.\ Execution Attribution:} Holding routing fixed to the official \texttt{cache-aware} router on both arms isolates \textbf{$+$1.1\%} net ($+2.5\%$ with prior turns), showing that co-deploying session-sticky routing with the execution patches drives the full $+15.6\%$ multi-turn gain.
  \item \textbf{Controlled Comparison vs.\ \texttt{vLLM 0.35.0}:} Sharing the \texttt{OpenAI} endpoint and identical sticky routing against \texttt{vLLM 0.35.0} (prefix caching enabled), the ported stack leads by \textbf{$+$4.0\%} net ($2,819 \to 2,932$\,tok/s) on a native node (and $+0.6\%$ to $+2.6\%$ on two sandboxed nodes), while \texttt{vLLM} maintains lower \texttt{C64} tail latency (Table~\ref{tab:sglang_sixturn}).
\end{enumerate}
Transferring this MoE-targeted serving patch set directly to dense \texttt{Qwen3.5-9B} without dense-model search leaves the MoE patches inactive, trailing \texttt{vLLM 0.35.0} by $9.1\%$--$14.0\%$ and showing why architecture-specific search matters.

\begin{table}[htbp]
  \centering
  \scriptsize
  \caption{\textbf{Realistic six-turn \texttt{SWE-Pro} serving replay on \texttt{Qwen3.5-35B-A3B} (8-GPU $4{\times}$TP2, pure BF16, 96 sessions $\times$ 6 turns, mean input 66.6k tokens, max 154.1k; \texttt{C16}/\texttt{C32}/\texttt{C64} geometric-mean throughput incl.\ drain).} Strictly separate from Tables~\ref{tab:sglang_serving}--\ref{tab:sglang_ablation_screen}. Against \texttt{SGLang 0.5.23+}, per-tier net gains are $+12.7\%$ (\texttt{C16}), $+27.5\%$ (\texttt{C32}), and $+7.6\%$ (\texttt{C64}), with \texttt{C64} TTFT P99 ratio swinging across reversed orders ($2.29\times$ vs.\ $0.44\times$). Against \texttt{vLLM 0.35.0} (prefix caching enabled), net throughput rises from $2,819$ to $2,932$\,tok/s while \texttt{C64} E2E P99 is $25.1$\,s ported vs.\ $23.0$\,s \texttt{vLLM}.}
  \label{tab:sglang_sixturn}
  \renewcommand{\arraystretch}{1.15}
  \setlength{\tabcolsep}{3.2pt}
  \begin{tabularx}{\textwidth}{lllrrY}
    \toprule
    \textbf{Comparison (vs.\ 5-Patch Port)} & \textbf{Model / Topo.} & \textbf{API / Routing} & \textbf{Net $\Delta$} & \textbf{With Prior} & \textbf{Key Notes} \\
    \midrule
    \rowcolor{rowtint}
    \textbf{\texttt{SGLang 0.5.23+} (end-to-end)} & \textbf{35B ($4{\times}$TP2)} & \textbf{Native: \texttt{cache-aware} vs.\ sticky} & \textbf{$+$15.6\%} & \textbf{$+$14.0\%} & \textbf{Dual-order; \texttt{C64} TTFT P99 order-dependent} \\
    \texttt{SGLang 0.5.23+} (same-router) & 35B ($4{\times}$TP2) & Native: both \texttt{cache-aware} & $+$1.1\% & $+$2.5\% & Dual-order; kernel gain under fixed router \\
    \texttt{vLLM 0.35.0} (native node) & 35B ($4{\times}$TP2) & \texttt{OpenAI}: both sticky & $+$4.0\% & $+$0.2\% & Same node; \texttt{C64} TTFT P99 $7.11$\,s ported vs.\ $1.50$\,s \texttt{vLLM} \\
    \texttt{vLLM 0.35.0} (sandbox $\times 2$) & 35B ($4{\times}$TP2) & \texttt{OpenAI}: both sticky & $+0.6/+2.6\%$ & $-2.6/+0.2\%$ & 2 dual-order nodes (node~1 / node~2) \\
    \bottomrule
  \end{tabularx}
\end{table}

\paragraph{Mixed-Workload Evolution, Ablation, and Cross-Engine Baselines.}
To trace end-to-end serving evolution alongside a broader set of engines and routers, we also ran five three-block paired benchmarks (30 execution slots total, zero errors or OOMs) on a fixed \textbf{192-request mixed replay} ($86.2$\,k output tokens/tier across 96 multi-turn \texttt{SWE-Pro} prefixes, 48 math/coding reasoning prompts, and 48 short interactive prompts; Table~\ref{tab:sglang_serving}).
Table~\ref{tab:sglang_serving} cleanly separates three comparisons:
(i)~on its original \texttt{SGLang 0.5.12} base, ten autonomous merges improved throughput by \textbf{$+$39.3\%} (with parity variance noted on two shared-prefix probes);
(ii)~in full-stack comparisons against frozen upstream \texttt{SGLang 0.5.23+} and \texttt{vLLM 0.35.0}, the evolved \texttt{0.5.12} stack led by $+24.0\%$ and $+21.5\%$; and
(iii)~porting the five non-conflicting discoveries onto frozen \texttt{SGLang 0.5.23+} delivers a clean \textbf{$+$17.7\%} same-parent speedup with \textbf{exact-zero maximum logprob difference} across 48 target-token pairs while passing all primary tail-latency checks, and leads \texttt{vLLM 0.35.0} by \textbf{$+$18.1\%} in throughput.

\begin{table}[htbp]
  \centering
  \scriptsize
  \caption{\textbf{Standalone \texttt{SGLang} BF16 serving on a 192-request mixed replay (8-GPU $4{\times}$TP2, 3 paired blocks/row, 30 execution slots, zero errors).} Per tier: 96 multi-turn \texttt{SWE-Pro} prefixes (12k--65k input tokens, 36.3\% of output tokens), 48 reasoning prompts (57.9\%), and 48 short interactive prompts (5.8\%). Speedup is $T_{\text{rival}}/T_{\text{cand}}-1$ on \texttt{C16}/\texttt{C32}/\texttt{C64} geometric-mean wall time (\texttt{C4} diagnostic; \texttt{SGL 0.5.23+} $=$ tuned \texttt{SGLang 0.5.23+}, \texttt{vLLM 0.35} $=$ \texttt{vLLM 0.35.0}). \texttt{Exact-0} denotes zero max logprob difference across 48 pairs with passing primary tail-latency checks; \texttt{0.5.12} evolved showed shared-prefix parity drift on two probes (mean $|\Delta|{=}0.032$, max $5.87$; parent varied up to $1.62$); \texttt{Tail} marks cross-engine \texttt{C64} TTFT P99 exceeding $1.75\times$ on reasoning/short subsets (and low-concurrency \texttt{C4} time-per-output-token (TPOT) P99 above $1.4\times$).}
  \label{tab:sglang_serving}
  \renewcommand{\arraystretch}{1.15}
  \setlength{\tabcolsep}{2.8pt}
  \begin{tabularx}{\textwidth}{Yrrrrrrc}
    \toprule
    \textbf{Paired Comparison} & \textbf{C16} & \textbf{C32} & \textbf{C64} & \textbf{3-Tier (s)} & \textbf{Spd.} & \textbf{C4 (s)} & \textbf{Checks} \\
    \midrule
    \multicolumn{8}{l}{\textbf{A. Same-Parent Autonomous Evolution (\texttt{SGLang 0.5.12} base $\to$ 10-merge evolved)}} \\
    \midrule
    \texttt{0.5.12} base $\to$ evolved & $+47.8\%$ & $+37.0\%$ & $+33.4\%$ & 25.18$\to$18.08 & $+39.3\%$ & 112.8$\to$84.6 & Parity \\
    \midrule
    \multicolumn{8}{l}{\textbf{B. Evolved \texttt{0.5.12} (Torch 2.11) vs.\ Frozen Upstream Baselines (Torch 2.14; Full-Stack)}} \\
    \midrule
    \texttt{SGL 0.5.23+} vs.\ \texttt{0.5.12} & $+29.5\%$ & $+24.6\%$ & $+18.3\%$ & 22.15$\to$17.85 & $+24.0\%$ & 82.8$\to$83.3 & Pass \\
    \texttt{vLLM 0.35} vs.\ \texttt{0.5.12} & $+21.4\%$ & $+22.6\%$ & $+20.5\%$ & 22.31$\to$18.36 & $+21.5\%$ & 81.4$\to$81.6 & Tail \\
    \midrule
    \multicolumn{8}{l}{\textbf{C. 5-Patch Port on Frozen \texttt{SGLang 0.5.23+}: Same-Parent vs.\ \texttt{0.5.23+}, Cross-Engine vs.\ \texttt{vLLM}}} \\
    \midrule
    \rowcolor{rowtint}
    \textbf{\texttt{SGL 0.5.23+} vs.\ 5-patch} & \textbf{$+$24.9\%} & \textbf{$+$17.8\%} & \textbf{$+$10.9\%} & \textbf{22.16$\to$18.83} & \textbf{$+$17.7\%} & \textbf{83.0$\to$79.8} & \textbf{Exact-0} \\
    \rowcolor{rowtint}
    \textbf{\texttt{vLLM 0.35} vs.\ 5-patch} & \textbf{$+$18.7\%} & \textbf{$+$21.4\%} & \textbf{$+$14.4\%} & \textbf{22.29$\to$18.87} & \textbf{$+$18.1\%} & \textbf{81.8$\to$79.1} & \textbf{Tail} \\
    \bottomrule
  \end{tabularx}
\end{table}

Two transfer lessons emerge from this suite:
\begin{enumerate}
  \item \textbf{Throughput vs.\ Tail-Latency Tradeoff:} Against \texttt{SGLang 0.5.23+}, the five-patch port achieves exact-zero logprob parity and clears every primary tail-latency check; against \texttt{vLLM 0.35.0}, the port leads substantially in aggregate throughput while \texttt{vLLM} achieves lower \texttt{C64} TTFT P99 on the reasoning ($2.25\times$) and short-interactive ($2.43\times$) subsets.
  \item \textbf{Negative Transfer Across Engine Versions:} Porting a sixth optimization from \texttt{0.5.12}---an exact-shape prefill CUDA-graph gate---regressed three-tier wall time on frozen \texttt{0.5.23+} by $+4.89\%$ ($19.00 \to 19.93$\,s). Offline replay over 407 long ($>512$-token) prefill batches explained why: \texttt{0.5.23+} already captures padded prefill graphs for all $407/407$ batches, whereas the legacy exact-shape gate rejected $228$ batches ($735$\,k tokens) back to eager execution.
\end{enumerate}

\paragraph{Ablation, Held-Out Workloads, and Cross-Engine Screens.}
Table~\ref{tab:sglang_ablation_screen} decomposes the $+17.7\%$ same-parent gain and tests external generalization on identical hardware.
In paired ablation, sticky session routing accounts for \textbf{1.13$\times$} speedup and the four kernel/tile-bank patches add a further \textbf{1.06$\times$}, both at exact-zero parity, while three unseen held-out workloads (long-prefix coding, long-CoT math, and mixed chat) show a consistent \textbf{1.07$\times$} four-tier speedup.
In single-node cross-engine screens on the same 192-request suite (Panel~B), the ported stack ($4,578$\,tok/s) stays well ahead of \texttt{SGLang} with \texttt{sglang\_router}, \texttt{NVIDIA Dynamo} + \texttt{vLLM}, \texttt{TensorRT-LLM 1.4}, and \texttt{LMDeploy}.

\begin{table}[htbp]
  \centering
  \scriptsize
  \caption{\textbf{Same-topology order-balanced ablation (3 blocks), held-out generalization, and single-node cross-engine screens on \texttt{Qwen3.5-35B-A3B} (8-GPU $4{\times}$TP2, pure BF16).} Panel~A decomposes the five-patch port via order-balanced pairing (all parity and SLO checks pass). Panel~B lists single-node screens on the 192-request replay, kept separate from paired comparisons (\texttt{NVIDIA Dynamo} ran KV-aware routing on \texttt{vLLM 0.35.0} with $71.8\%$ worker prefix hits but zero hybrid KV events ingested at the frontend; \texttt{TensorRT-LLM 1.4.0rc6} ran text-only with vision encoder disabled, $94.9\%$ probe argmax).}
  \label{tab:sglang_ablation_screen}
  \renewcommand{\arraystretch}{1.14}
  \setlength{\tabcolsep}{3.2pt}
  \begin{tabularx}{\textwidth}{Yrrrrl}
    \toprule
    \multicolumn{6}{l}{\textbf{A. Same-Topology Paired Ablation \& Held-Out Generalization (\texttt{SGLang 0.5.23+} $\to$ 5-Patch Port)}} \\
    \midrule
    \textbf{Evaluation / Pair} & \textbf{3-Tier Wall (s)} & \textbf{3-Tier Spd.} & \textbf{4-Tier Wall (s)} & \textbf{4-Tier Spd.} & \textbf{Parity / Checks} \\
    \midrule
    Ablation 1: \texttt{0.5.23+} $\to$ sticky-only & $22.20 \to 19.73$ & 1.13$\times$ & $30.92 \to 28.49$ & 1.09$\times$ & 48/48 exact-0; SLOs pass \\
    Ablation 2: sticky $\to$ 5-patch (4 kernels) & $19.78 \to 18.72$ & 1.06$\times$ & $28.46 \to 26.80$ & 1.06$\times$ & 48/48 exact-0; SLOs pass \\
    Held-out: Long-prefix coding & $15.84 \to 15.01$ & 1.06$\times$ & $22.23 \to 20.90$ & 1.06$\times$ & 16/16 exact-0 parity \\
    Held-out: Long-CoT math decode & $119.71 \to 112.72$ & 1.06$\times$ & $172.50 \to 161.56$ & 1.07$\times$ & 16/16 exact-0 parity \\
    Held-out: Mixed chat (ShareGPT) & $17.70 \to 16.62$ & 1.06$\times$ & $24.61 \to 23.12$ & 1.06$\times$ & 16/16 exact-0; 4-tier GM \textbf{1.07$\times$} \\
    \midrule
    \multicolumn{6}{l}{\textbf{B. Single-Node Cross-Engine Screens on 192-Request Replay (Non-Paired)}} \\
    \midrule
    \textbf{Rival Category / Engine} & \textbf{3-Tier Wall (s)} & \textbf{3-Tier tok/s} & \textbf{4-Tier Wall (s)} & \textbf{4-Tier tok/s} & \textbf{Notes} \\
    \midrule
    \rowcolor{rowtint}
    \textbf{Ref.: 5-Patch Port on \texttt{SGLang 0.5.23+}} & \textbf{18.83} & \textbf{4,578} & --- & --- & \textbf{Paired ref.\ (Table~\ref{tab:sglang_serving}); 48/48 exact-0} \\
    Routing: \texttt{SGLang} + \texttt{sglang\_router 0.3.2} & 20.86 & 4,130 & 29.98 & 2,874 & Zero err; \texttt{cache-aware} (hit rate 0.86) \\
    Routing: \texttt{NVIDIA Dynamo} + \texttt{vLLM 0.35.0} & 23.44 & 3,677 & 32.97 & 2,614 & Zero err; 0 KV events ingested \\
    Runtime: \texttt{TensorRT-LLM 1.4.0rc6} (PyTorch) & 36.12 & 2,386 & 47.37 & 1,819 & Zero err; text-only mode \\
    Engine: \texttt{LMDeploy} & 36.69 & 2,349 & 54.83 & 1,572 & Zero err; 16/16 parity \\
    \bottomrule
  \end{tabularx}
\end{table}

\subsection{Cross-Stack Transfer to \texttt{Slime} (Megatron + SGLang)}
\label{sec:slime}

Finally, deploying \SysName{} on \texttt{Slime} (3D-parallel Megatron-LM plus \texttt{SGLang}) on full-context multi-turn coding (\texttt{Qwen3.5-35B-A3B}) tests whether the unchanged compounding loop and verification core generalize across a completely different training and serving software stack.
In the initial profile ($5,462$\,s/step), actor updates dominated ($47.9\%$), followed by external sandboxes ($26.4\%$) and rollout generation ($23.3\%$).
Across 146 proposals, \SysName{} landed \textbf{10 verified merges spanning all three subsystems} (8 Megatron actor, 1 \texttt{SGLang} rollout, and 1 environment adapter; full breakdown in Appendix~\ref{app:provenance}):
\begin{itemize}
  \item \textbf{Environment adapter:} A host-side incremental suffix BPE tokenizer cut 213k-history re-tokenization $255\times$ ($562 \to 2.2$\,ms), reducing paired environment latency by $84.0\%$ without touching frozen containers.
  \item \textbf{Rollout generation:} Enabling longest-prefix-match scheduling in \texttt{SGLang} cut generation latency by $13.1\%$ ($1.15\times$ throughput).
  \item \textbf{Megatron actor updates:} Tensor- and context-parallel zero-loss-mask compaction (with an autograd guard preventing empty-rank collective deadlocks), zero-advantage skipping, microbatch regrouping, shared-expert overlap, and a compact LM head compressed 8-GPU actor replay by \textbf{6.58$\times$} ($118.1 \to 17.9$\,s) while saving $24.6$\,GiB/GPU of peak memory ($70.4 \to 45.8$\,GiB).
\end{itemize}
In same-node paired whole-step verification after merge~6 (128 multi-turn episodes, all parity checks passing), \SysName{} delivered \textbf{1.40$\times$} whole-step speedup ($4,136 \to 2,952$\,s), \textbf{1.53$\times$} non-environment speedup, and \textbf{1.71$\times$} Megatron actor speedup ($18.8\text{k} \to 31.5\text{k}$\,tok/s); the final four merges further trimmed memory and lifted actor throughput to $33.1\text{k}$\,tok/s ($2,928$\,s/step; cross-stack lessons in Appendix~\ref{app:extra_cases}).

\section{Evidence Reuse, Verification Audit, and Compute Economics}
\label{sec:audit}

Having examined end-to-end speedups, compounding discoveries, and transfer boundaries across stacks, we inspect the 471-proposal audited cohort targeting Qwen3.5-35B-A3B---\texttt{verl} coding-agent RL (297 proposals), standalone \texttt{vLLM 0.19.1} serving (142 proposals), and the initial \texttt{Slime} multi-turn RL audit cutoff (32 proposals; Table~\ref{tab:campaigns}, kept distinct from \texttt{SGLang} and the extended \texttt{Slime} campaign)---to examine how workers reused prior evidence, how the frozen verification substrate kept that record clean, and how search compute amortizes.

\begin{table}[htbp]
  \centering
  \small
  \caption{\textbf{Unified campaign setup and resource summary across three audited target stacks.} All stacks ran on 8-GPU nodes using \texttt{DeepSeek-V4.1-Flash-1017} for parallel coding workers and primary isolated verifiers, with sparse \texttt{GPT-6.2-Sol} escalation (Section~\ref{sec:design_memory}). Paired Bench GPU-h measures completed paired subsystem compute under the unified harness (cluster overhead and payback in Appendix~\ref{app:costs}); \texttt{Slime}'s 32-proposal audit cutoff preceded its extended 146-proposal, 10-merge campaign (Section~\ref{sec:slime}).}
  \label{tab:campaigns}
  \renewcommand{\arraystretch}{1.14}
  \resizebox{\textwidth}{!}{%
  \begin{tabular}{lrrrrr}
    \toprule
    \textbf{Target Stack} & \textbf{Proposals} & \textbf{Benchmarked} & \textbf{Paired Bench GPU-h} & \textbf{Surviving Merges} & \textbf{Rollbacks} \\
    \midrule
    \texttt{verl} 262k Coding RL & 297 & 223 & 953.5 & 28 & 6 \\
    \texttt{vLLM} 8-GPU Serving & 142 & 125 & 409.1 & 4 & 0 \\
    \texttt{Slime} 262k Coding RL & 32 & 18 & 97.8 & 4 & 0 \\
    \midrule
    \rowcolor{rowtint}
    \textbf{Total (Audited Cohort)} & \textbf{471} & \textbf{366} & \textbf{1,460.4} & \textbf{36} & \textbf{6} \\
    \bottomrule
  \end{tabular}}
\end{table}

\subsection{Cross-Worker Evidence Reuse Across Campaigns}
\label{sec:audit_reuse}

Across the 471-proposal corpus, workers accumulated \textbf{7,612 structured knowledge entries} and \textbf{1,213 scoped dead-end warnings}, with \textbf{$80.1\%$--$81.5\%$} of parseable citations referencing findings authored by a different worker.
In a first-half versus second-half split of the campaigns, crash and unit-test failure rates dropped sharply on both \texttt{verl} ($23.0\% \rightarrow 11.4\%$) and \texttt{vLLM} ($14.1\% \rightarrow 0.0\%$), alongside lower duplicate and contract rejections ($10.1\% \rightarrow 2.7\%$ on \texttt{verl}; $14.1\% \rightarrow 8.4\%$ on \texttt{vLLM}; Appendix~\ref{app:audit_full}).
Alongside the traceable causal lineages in Section~\ref{sec:discoveries}, these observational campaign trends illustrate how workers increasingly drew on prior empirical records as campaigns progressed.

\subsection{Keeping the Record Clean: Four-Gate Audit and EB-$t$ Validation}
\label{sec:audit_gates}

\begin{figure}[htbp]
  \centering
  \includegraphics[width=\textwidth]{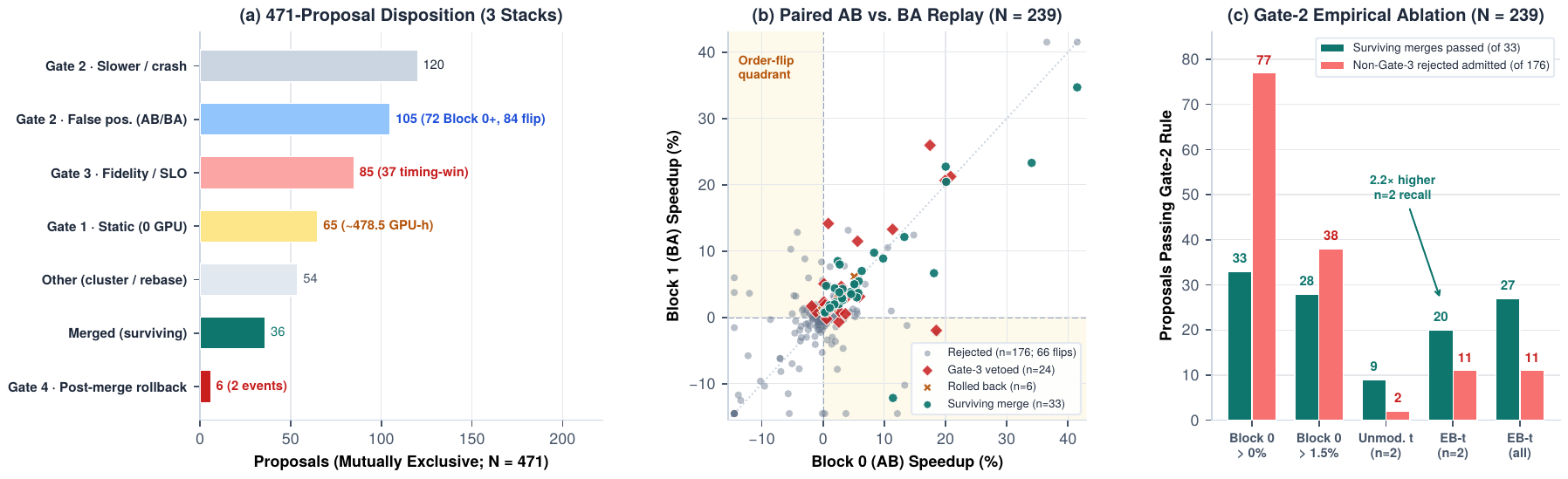}
  \caption{\textbf{Offline verification audit across 471 proposals and Gate~2 validation across 239 multi-block runs.} (a) Mutually exclusive final dispositions summing to 471 (parentheticals denote in-column subsets). (b) Block~0 (\texttt{AB}) vs.\ Block~1 (\texttt{BA}) speedups across 239 multi-block proposals (axes clipped to $[-15\%, +42\%]$; 17 outliers clamped): shaded quadrants mark order-flip regressions; red diamonds mark Gate-3 timing-winning vetoes. (c) Comparison of five Gate-2 decision rules on the same 239 proposals.}
  \label{fig:audit}
\end{figure}

To measure how often each defense layer in the frozen verification substrate protected trunk and shared memory without rerunning benchmarks, we executed a zero-GPU offline gate replay across all 471 proposals; Figure~\ref{fig:audit}a partitions every proposal into seven mutually exclusive final dispositions summing to 471 (per-stack breakdown in Appendix~\ref{app:audit_full}).

Three audit findings show why keeping the shared empirical base clean requires all four verification gates rather than a single timing check.
First, \textbf{Gate~1 static prechecks blocked 65 proposals} (frozen-path edits, unauthorized precision switches, telemetry violations, and duplicate diffs) before allocating a GPU, saving an estimated $478.5$ mean ($309.1$ median) GPU-hours based on per-stack benchmark cost distributions.
Second, \textbf{Gate~2 paired statistics blocked 105 rejected proposals with at least one positive timing block} (plus 120 slower or crashing candidates).
Within that 105-proposal bucket, three overlapping subsets highlight how easily single-order benchmarks mislead: all \textbf{105} achieved a positive speedup on at least one block, \textbf{72} won their first block (Block~0), and \textbf{84} reversed sign across their collected order-reversed blocks on the same node---for instance, $+18.5\%$ in \texttt{AB} order versus $-2.4\%$ in \texttt{BA} order.
Third, \textbf{Gate~3 blocked 85 proposals} (13 at pre-benchmark CPU unit smoke and 72 at post-benchmark fidelity, SLO, or isolated review gates), including \textbf{37 proposals that won their timing benchmarks}---such as the Section~\ref{sec:design} gradient-drift veto, a faster \texttt{vLLM} patch that collapsed three random seeds to identical outputs, and two \texttt{Slime} patches ($+40.4\%$ and $+43.2\%$) that failed quality checks.
Even among patches clearing all single-stage checks, \textbf{Gate~4} periodic whole-step verification caught and automatically reverted two faulty batches (6 patches total): the colocated wake-up OOM analyzed in Section~\ref{sec:case_zerocopy} and a $+8.96\%$ paired whole-step regression.

\paragraph{Empirical Validation of Conservative Empirical-Bayes Gating (Eq.~(\ref{eq:eb_stats})).}
To test whether conservative Empirical-Bayes moderation adds measurable value beyond simpler gating rules, we replayed all \textbf{239 proposals} in the audited cohort that completed at least two valid paired blocks ($33$ of $36$ surviving merges completing $\ge 2$ paired blocks---three entered via single-block or contract-ratified tracks---$24$ Gate-3 timing-winning vetoes, $6$ Gate-4 rollbacks, and $176$ proposals rejected outside Gate~3; Figure~\ref{fig:audit}b--c).
In Figure~\ref{fig:audit}b, surviving merges cluster tightly along the positive diagonal (only $1/33$ flipped sign between Block~0 and Block~1), whereas $66/176$ ($37.5\%$) of proposals rejected outside Gate~3 fall in the shaded first-two-block (Block~0 vs.\ Block~1) sign-flip quadrants.
Figure~\ref{fig:audit}c compares five Gate-2 rules on the exact same 239 proposals:
accepting any positive first block ($\text{Block~0} > 0\%$) passes all $33/33$ merges but admits \textbf{77} historically rejected proposals outside Gate~3; raising the single-block threshold to the calibrated A/A $95$th-percentile log-ratio floor ($d_0 > 0.015$, $\approx 1.5\%$ latency reduction) still admits \textbf{38} while dropping five merges ($28/33$).
Conversely, applying an unmoderated paired-$t$ test at the same sequential Bonferroni level ($\alpha/3$, $\alpha{=}0.05$, $\text{df}{=}1$, $t_{\text{crit}}{=}19.08$) suppresses spurious passes ($2$ admitted) but is severely underpowered at $n{=}2$, passing only \textbf{9/33 ($27\%$)} of surviving merges (and $20/33$ across all collected blocks).
Our Empirical-Bayes moderated-$t$ rule (Eq.~(\ref{eq:eb_stats})) bridges this small-sample gap: at $n{=}2$, it passes \textbf{20/33} surviving merges ($2.2\times$ unmoderated paired-$t$ recall) while admitting only \textbf{11/176} historically rejected proposals into review---$7.0\times$ fewer than $\text{Block~0} > 0\%$; in a separate fixed-horizon evaluation over all collected blocks, recall rises to \textbf{27/33 ($82\%$)} (the remaining six entered via non-inferiority or contract-ratified tracks) with \textbf{11/176} admissions.

\paragraph{Adapter Granularity Lessons.}
Operating the same verification substrate across the audited training and serving stacks clarified two adapter-design rules.
First, serving adapters separate warm steady-state evaluation from cold-start startup optimization so persistent-cache warmup does not confound steady-state throughput.
Second, colocated RL adapters enforce multi-phase sleep/wake windows and paired relative KL checks as minimum fidelity units, preserving cross-phase drafter state and hybrid-attention scheduling (Appendix~\ref{app:ablation}).

\subsection{Search Compute Economics and Fleet Payback}
\label{sec:economics}

\begin{figure}[htbp]
  \centering
  \includegraphics[width=\textwidth]{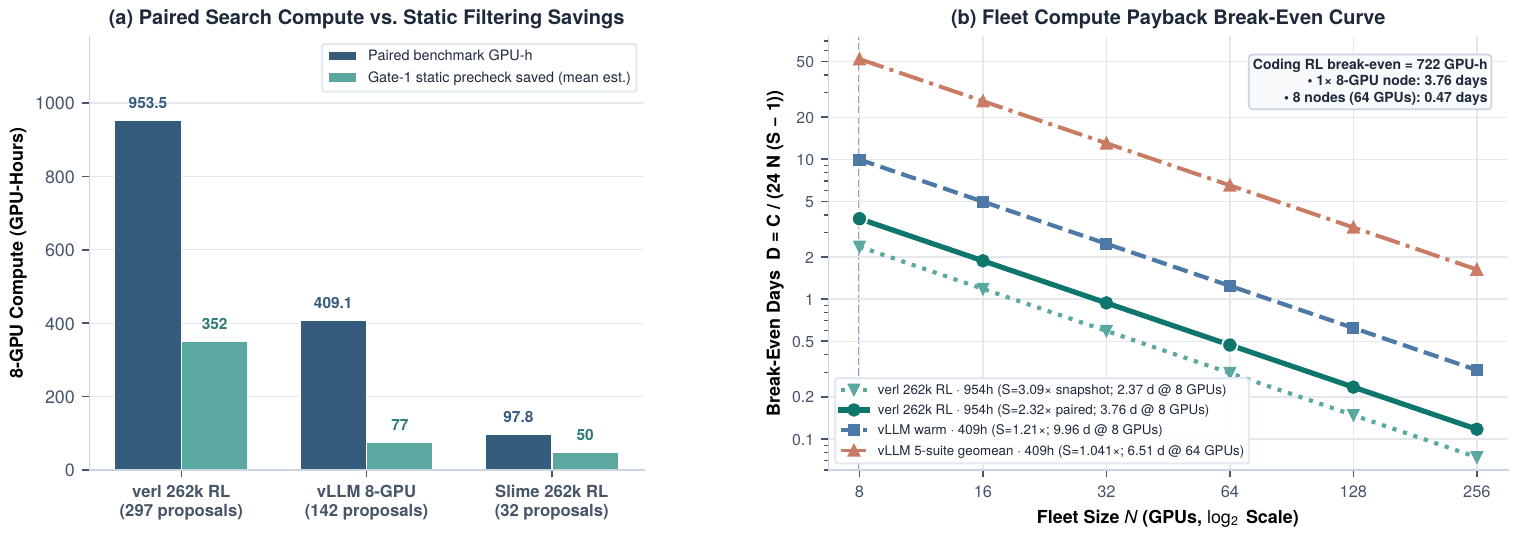}
  \caption{\textbf{Paired search compute versus static filtering savings and fleet payback scaling.} (a) Completed paired subsystem benchmark GPU-hours across the three audited stacks (Table~\ref{tab:campaigns}; Appendix~\ref{app:costs}) alongside mean GPU-hours saved by Gate~1 zero-GPU static prechecks. (b) Fleet break-even days $D_{\text{break}}(N) = C_{\text{search}} / (24N(S-1))$ across $8$ to $256$ GPUs.}
  \label{fig:economics}
\end{figure}

Autonomous systems optimization only pays off if verified end-to-end speedups amortize the GPU compute spent searching and benchmarking.
Under the paired-benchmark accounting in Table~\ref{tab:campaigns} (Appendix~\ref{app:costs}), search consumed \textbf{953.5\,GPU-h} on \texttt{verl}, \textbf{409.1\,GPU-h} on \texttt{vLLM}, and \textbf{97.8\,GPU-h} on \texttt{Slime} (\textbf{1,460.4\,GPU-h} total, alongside $478.5$ mean GPU-hours avoided by Gate~1 static prechecks; Figure~\ref{fig:economics}a).
On the unified \texttt{Slime} harness, queue-wall overhead above paired subsystem compute fell below $2\%$ ($99.3$ vs.\ $97.8$\,GPU-h), and \texttt{verl} hit $4.04\times$ learner speedup within $\sim$298\,GPU-h (proposal~54), with subsequent budget compounding rollout-stage gains across MTP, selective MoE-FP8, and serving kernels.

To evaluate amortization independently of cluster size, every GPU-hour spent running an evolved stack at speedup $S > 1$ avoids $(S - 1)$ baseline GPU-hours, so search breaks even after $C_{\text{break}} = C_{\text{search}} / (S - 1)$ evolved GPU-hours---or $D_{\text{break}}(N) = C_{\text{search}} / (24 N (S - 1))$ days on an $N$-GPU fleet assuming identical per-GPU savings (Figure~\ref{fig:economics}b).
On our primary \textbf{coding-agent RL} workload at the balanced paired whole-step speedup ($S{=}2.32\times$), paired-benchmark search compute ($953.5$\,GPU-h) breaks even after \textbf{722\,GPU-hours} of evolved training---\textbf{3.8\,days on a single 8-GPU node} or \textbf{0.5\,days} on a 64-GPU cluster (under one day on 64 GPUs even under the broader cluster-overhead estimate in Appendix~\ref{app:costs}).
On \texttt{vLLM} ($409.1$\,GPU-h, $S{=}1.214\times$), search breaks even in \textbf{10.0\,days} on one 8-GPU node (\textbf{1.2\,days} on 64 GPUs).
Once initial search amortizes, the evolved stack acts as reusable infrastructure that transfers across runs and model sizes at zero marginal search cost---as seen on dense \texttt{Qwen3.5-9B} 200-step math RL ($S{=}1.65\times$).

\section{Related Work and Conclusion}
\label{sec:related_conclusion}

\subsection{Related Work}
\label{sec:related}

We situate \SysName{} along three lines of prior work spanning autonomous systems optimization, self-improving agents, and reliable evaluation.

\paragraph{Autonomous Optimization of Code and AI Systems.}
FunSearch \cite{romeraparedes2024funsearch}, AlphaEvolve \cite{novikov2025alphaevolve}, ADRS \cite{cheng2025adrs}, KernelAgent \cite{cheng2026kernelagent}, and GLM's Infra Agent \cite{zai2026infra} demonstrate that LLM-guided search can accelerate algorithms, isolated GPU kernels, and serving components under executable evaluators, while EvoTrainer \cite{chen2026evotrainer} co-evolves RL policies and harnesses to improve task capability.
\SysName{} extends autonomous code search to sustained, contract-preserving efficiency evolution across live, untruncated long-context distributed RL training stacks (\texttt{verl} \cite{sheng2024hybridflow}, \texttt{Slime}) and multi-GPU serving (\texttt{vLLM}, \texttt{SGLang}), where external sandbox drift, colocated phase transitions, cross-version transfer regressions, and long-horizon RL convergence dominate.

\paragraph{Autonomous Experimentation, Self-Improvement, and Memory.}
AI Scientist-v2 \cite{yamada2025aiscientistv2}, AIDE \cite{jiang2025aide}, Curie \cite{kon2025curie}, RSI-Master \cite{du2026rsimaster}, AutoScientists \cite{gao2026autoscientists}, and EvoScientist \cite{evoscientist2026} structure automated research via tree search, controlled transitions, and multi-agent graphs, building on classical multi-fidelity screening \cite{snoek2012bo,li2016hyperband,li2018asha} alongside recent multi-fidelity LLM configuration search \cite{guo2026autollmresearch} and simulator-assisted exploration \cite{zheng2026dreamrsi}.
Self-modifying agent lines---STOP \cite{zelikman2023stop}, SICA \cite{robeyns2025sica}, the Darwin G\"odel Machine \cite{zhang2025dgm}, Hyperagents \cite{zhang2026hyperagents}, AIDE$^2$ \cite{srikanth2026aide2}, and R$^2$ Flow \cite{zhang2026r2flow}---allow agents to modify their own code or meta-procedures, while Reflexion, AWM, ACE, ReasoningBank, PACEvolve, PACEvolve++, and RRSI adapt base models through non-parametric memory, search regularization, or test-time advisor learning \cite{shinn2023reflexion,wang2024awm,zhang2025ace,ouyang2025reasoningbank,yan2026pacevolve,yan2026pacevolvepp,xia2026rrsi}.
Unlike agent-written memory systems or bare patch archives, \SysName{} keeps agent weights and the verification kernel fixed while allowing only the frozen verifier to seal empirical records and scoped \texttt{(mechanism, parent, bench)} failure boundaries into the read-only mirror---so later workers inherit trustworthy evidence on both repairable failures and local transfer limits.

\paragraph{Reliable Evaluation and Anti-Exploitation.}
Methodological work in systems benchmarking \cite{kalibera2013benchmarking}, few-run RL evaluation \cite{agarwal2021precipice}, and adaptive data analysis \cite{dwork2015adaptive} warns against noisy point estimates and repeated holdout queries.
More recently, PaperBench \cite{starace2025paperbench} and RSIGym \cite{meng2026rsigym} advance rubric-validated and permission-controlled agent evaluation environments, while PostTrainBench \cite{rank2026posttrainbench}, BenchGuard \cite{benchguard2026}, and Rollout Cards \cite{masters2026rolloutcards} document evaluator exploitation and advocate provenance auditing.
\SysName{} operationalizes these principles in executable code through isolated agent worktrees, evidence-only review, fixed-denominator order-balanced testing, and post-merge rollback.

\subsection{Conclusion}
\label{sec:conclusion}

How much faster can autonomous coding agents make state-of-the-art LLM training and serving systems?
Across four 8-GPU stacks---\texttt{verl}, \texttt{Slime}, \texttt{vLLM}, and \texttt{SGLang}---our results show that agents can deliver multi-fold end-to-end speedups and outperform contemporary human-engineered systems when autonomous search is structured as \emph{grounded compounding} over a frozen verification substrate.
Rather than stopping at one-shot kernel synthesis or retaining a flat archive of accepted patches, \SysName{} agents continuously combine prior systems techniques, targeted hardware microprobes, and sealed empirical records so later workers distinguish a failed experiment from a failed idea and a local gain from a transferable mechanism.
Placing a small, frozen four-gate verification core behind a strict read/write boundary greatly reduces the risk that cluster drift, order bias, or silent contract regressions propagate through shared context.
Together, our multi-agent compounding lineages, cross-stack speedups, and long-horizon RL fidelity results point toward a practical paradigm in which autonomous coding agents act as empirical systems engineers---continuously generating, testing, and refining reusable infrastructure knowledge alongside human teams.

\FloatBarrier
\bibliographystyle{unsrtnat}
\bibliography{references}

\clearpage
\appendix
\renewcommand{\thesection}{A\arabic{section}}

\section{System Configurations and Verification Modules}
\label{app:provenance}

\begin{itemize}
  \item \textbf{Target Models and Hardware:} All training and serving runs execute on 8-GPU nodes evaluating \textbf{Qwen3.5-35B-A3B} (hybrid Gated DeltaNet + 256 routed experts) and \textbf{Qwen3.5-9B} (dense). Default milestones keep full BF16 precision across all modules, while selective MoE-FP8 applies blockwise $128{\times}128$ E4M3 quantization exclusively to inference-side 3D routed \texttt{FusedMoE} GEMMs while keeping Learner, Attention, GDN, MoE routers, LM head, KV cache, and the MTP drafter (explicitly guarded against quantization) in BF16/FP32. On dense Qwen3.5-9B math RL, the evolved stack executes in BF16 with native MTP ($k{=}3$), whereas the dense 9B coding-RL fixed-replay comparison runs pure BF16 without MTP.
  \item \textbf{\texttt{verl} Milestone Progression:}
    Frozen tuned BF16 baseline
    $\rightarrow$ Kernel \& Scheduling Stage (25 AI-authored BF16 patches)
    $\rightarrow$ + Native MTP ($k{=}3$, contract-ratified)
    $\rightarrow$ + Selective MoE-FP8 (contract-ratified; per-block replay receipts in Table~\ref{tab:ablation_perblock})
    $\rightarrow$ Final Evolved Stack (+ sticky least-loaded episode router).
  \item \textbf{Cross-Stack Scope, \texttt{SGLang} Frozen Baselines, and \texttt{Slime} Per-Merge Breakdown:} Standalone \texttt{vLLM 0.19.1} warm baseline $\rightarrow$ evolved trunk (4 verified merges: 3 steady-state serving plus 1 persistent-cache startup); standalone \texttt{SGLang} BF16 serving evaluated across two separate protocols: a realistic 6-turn \texttt{SWE-Pro} multi-turn replay ($96{\times}6 = 576$ timed turns + $91$ prior requests, mean input $66,649$, max $154,064$, $188,544$ timed output tokens/tier across \texttt{C16}/\texttt{C32}/\texttt{C64}, comparing 5 ported \texttt{0.5.12} patches on frozen \texttt{SGLang 0.5.23+} (\texttt{main} commit \texttt{937059aa}, Dec.\ 2026) against tuned \texttt{SGLang 0.5.23+} with official \texttt{cache-aware} routing and against \texttt{vLLM 0.35.0} under identical sticky routing) and an earlier 192-request mixed generation replay (96 \texttt{SWE-Pro 730} 6-turn prefixes from 16 trajectories at 12,337--65,507 input tokens, median 50,642.5, plus 48 reasoning and 48 short-interactive requests under a 262,144-token model limit; \texttt{0.5.12} parent \texttt{bccd3219} $\rightarrow$ 10-merge \texttt{2ce8d54}, plus 5-optimization transfer onto frozen upstream \texttt{SGLang 0.5.23+} \texttt{937059aa} compared against tuned \texttt{SGLang 0.5.23+} and \texttt{vLLM 0.35.0}); runs interrupted by preemption or incomplete telemetry were excluded without splicing and all complete runs are reported; \texttt{Slime} long-context multi-turn trunk (audit cohort: 32 proposals, 4 merges; extended campaign: 146 proposals, 10 merges): first-fit decreasing (FFD) packing ($+4.1\%$), TP+CP compaction ($+2.6\%$), capacity-bounded bin packing ($+9.4\%$), suffix BPE tokenizer ($-84.0\%$ env latency / $255\times$ re-tokenization), zero-advantage backward skip ($+45.3\%$), runtime microbatch regrouping ($+24.6\%$), shared-expert overlap ($+4.5\%$), compact LM-head ($+7.7\%$ / $-24.6$\,GiB VRAM), SGLang longest-prefix-match (\texttt{lpm}) rollout ($-13.1\%$ latency), and isolated forward skip ($+62.5\%$; final trunk $\max|\Delta\text{logprob}| = 0.0158 \le 0.15$).
  \item \textbf{Verification Core Modules:} The frozen verification core spans six compact modules: static AST invariants, zero-dependency Empirical-Bayes moderated-$t$ sequential statistics, sealed evidence bundling isolated from untrusted author notes, symlink-safe read-only mirroring and workspace write boundaries, post-merge whole-step accounting and rollback, and an offline incident regression suite (17 sanitized fixtures).
  \item \textbf{Project Page and Artifact Release:} An \href{https://chihaya-anon-chan.github.io/StackEvolve/}{interactive project page} accompanies this preprint with sanitized case walkthroughs, the 471-proposal audit explorer, and key AI-discovered patch summaries. Subsequent open-source releases will package the cluster-agnostic \SysName{} verification harness, target-stack adapters, and incident regression fixtures alongside the evolved \texttt{verl} Qwen3.5 training recipes, the 5-stage ablation harness, and the upstream \texttt{vLLM 0.19.1} multi-turn alignment guard.
\end{itemize}

\begin{algorithm}[htbp]
\caption{Verification and Post-Merge Rollback Loop in \SysName{}}
\label{alg:ratchet}
\small
\begin{algorithmic}[1]
\Require Candidate diff $\Delta$ from isolated worktree, frozen contract $\mathcal{C}$, current trunk $H$, noise prior $(s_0, \nu_0)$
\If{$\neg\textsc{ASTScopePrecheck}(\Delta, \mathcal{C})$} \Comment{Gate 1: static AST \& scope guard (0 GPU)}
  \State \Return \textsc{Reject}(\texttt{Gate1}, $\Delta$)
\EndIf
\If{$\neg\textsc{UnitSmoke}(\Delta)$} \Comment{Gate 3 (pre-bench): CPU smoke \& scope check}
  \State \Return \textsc{Reject}(\texttt{Gate3}, $\Delta$)
\EndIf
\State $\mathcal{P} \gets \textsc{RunPairedBlocks}(H, H \oplus \Delta, \text{denom}=N_{\text{orig}})$ \Comment{Gate 2: same-node order-balanced pairing}
\If{$\neg\textsc{WorkloadParity}(\mathcal{P})$} \Comment{Fail-closed workload conservation}
  \State \Return \textsc{Reject}(\texttt{Gate2-Parity}, $\mathcal{P}$)
\EndIf
\State $v \gets \textsc{EBModeratedT}(\mathcal{P}, s_0, \nu_0)$ \Comment{Eq.~(\ref{eq:eb_stats}); looks $n \in \{2,4,8\}$}
\If{$v \neq \texttt{MERGE}$}
  \State \Return \textsc{RejectOrExtend}($v, \mathcal{P}$) \Comment{Reject if $\bar{d}\le 0$/budget hit; else queue next look}
\EndIf
\State $\mathcal{F} \gets \textsc{BuildEvidenceBundle}(\mathcal{P}, \Delta)$ \Comment{Gate 3: bundle measured data; exclude author notes}
\If{$\neg\textsc{FidelitySLOGates}(\mathcal{F}, \Delta) \lor \neg\textsc{IsolatedReviewer}(\mathcal{F})$}
  \State \Return \textsc{Reject}(\texttt{Gate3}, $\mathcal{F}$)
\EndIf
\State $H' \gets \textsc{AtomicMergeIfHead}(H, \Delta)$ \Comment{Advance trunk only if head $= H$; else supersede}
\If{\textsc{ShouldRunWholeStepCheck}($H'$)} \Comment{Gate 4: periodic multi-phase full-step guard}
  \If{$\neg\textsc{WholeStepCheck}(H')$}
    \State $H' \gets \textsc{AutoRollback}(H')$ \Comment{Revert commit batch on OOM, crash, or regression}
  \EndIf
\EndIf
\State \textsc{UpdateSharedContext}($\mathcal{F}, H'$) \Comment{Refresh profiles, scoped failure entries (incl.\ rejects) \& read-only mirror}
\end{algorithmic}
\end{algorithm}

\section{Statistical Calibration, Per-Block Ablation Receipts, and FP8 Checks}
\label{app:protocol}
\label{app:ablation}

\paragraph{Prior Calibration and Non-Inferiority Variant.}
For each benchmark schema, \SysName{} estimates the empirical noise scale $s_0$ across recent scale-compatible historical proposals (excluding the candidate under test) by normalizing each proposal's within-batch log-ratio variance $s_j^2$ by the exact median $m_{\chi^2}(\text{df}_j)$ of $\chi^2_{\text{df}_j} / \text{df}_j$---a $\chi^2$ median correction keeping small-$\text{df}$ scale estimates well-calibrated: $s_0 = \sqrt{\text{median}_j(s_j^2 / m_{\chi^2}(\text{df}_j))}$ (falling back to registered A/A null calibration when fewer than three historical anchors exist).
Candidates clearing $t_{\text{eff}} > 0$ and $p_{\text{one}} < \alpha / |\mathcal{L}|$ ($\alpha{=}0.05$, nominal tail evaluated via the regularized incomplete-beta Student-$t$ CDF) advance with a Bayes-shrunk gain estimate $(e^{\bar{d}}-1)\frac{t_{\text{eff}}^2}{1+t_{\text{eff}}^2}$.
For memory or stability patches, the same moderated-$t$ machinery supports one-sided non-inferiority testing ($H_0: \mu \le -\delta_{\text{NI}}$ vs.\ $H_1: \mu > -\delta_{\text{NI}}$) using smooth prior-df weighting $\text{df}_{\text{eff}} = (n-1) + \nu_0 s_0^2 / (s_0^2 + s_{\text{obs}}^2)$.

\paragraph{Per-Block Paired Ablation Receipts.}
Each paired AB/BA block executes parent (\texttt{A}) and candidate (\texttt{B}) back-to-back on the identical 8-GPU node with balanced order reversal (one \texttt{AB} and one \texttt{BA} block per stage), exact workload conservation, and runtime activation checks.
Table~\ref{tab:ablation_perblock} records all 10/10 completed 262k-context ablation blocks, original valid token denominators, and observed MTP acceptance rates; Table~\ref{tab:w1_paired} records the balanced 2-block (Block~0 AB + Block~1 BA) same-window whole-step comparison between the frozen BF16 baseline and the final release stack, including full per-block PPO KL and clip-fraction diagnostics; and Table~\ref{tab:kl_probe} documents the follow-up deterministic 8-GPU multi-turn KL probe.

\begin{table}[htbp]
  \centering
  \small
  \caption{\textbf{Per-Block Full-Context (262k) Paired Ablation Receipts (8-GPU Node, 10/10 Blocks Complete).} Update rows report actor-update wall time and median normalized latency (ms per 1k original valid tokens); rollout rows report aggregate request-seconds and observed MTP acceptance rate.}
  \label{tab:ablation_perblock}
  \renewcommand{\arraystretch}{1.14}
  \resizebox{\textwidth}{!}{%
  \begin{tabular}{llccrrrl}
    \toprule
    \textbf{Ablation Stage} & \textbf{Phase} & \textbf{Block (Ord.)} & \textbf{Orig.\ Valid Tok} & \textbf{Parent (s)} & \textbf{Cand (s)} & \textbf{Speedup} & \textbf{Runtime Activation / Median Norm.\ Latency} \\
    \midrule
    \multirow{2}{*}{\textbf{Compute \& mem.}} & \multirow{2}{*}{Update} & Block 1 (AB) & 2,133,696 & 891.065 & 413.673 & 2.154$\times$ & PASS; FA3 hit, 0 zero-adv skips \\
     &  & Block 2 (BA) & 2,389,775 & 901.868 & 431.322 & 2.091$\times$ & PASS; median $397.50 \to 187.18$\,ms/1k (\textbf{2.124$\times$}) \\
    \midrule
    \multirow{2}{*}{\textbf{Lockstep sched.}} & \multirow{2}{*}{Update} & Block 1 (AB) & 2,133,696 & 412.582 & 106.911 & 3.859$\times$ & PASS; zero-adv fold \& redeal active \\
     &  & Block 2 (BA) & 2,389,775 & 424.497 & 156.629 & 2.710$\times$ & PASS; median $185.50 \to 57.82$\,ms/1k (\textbf{3.208$\times$}) \\
    \midrule
    \multirow{2}{*}{\textbf{Direct update E2E}} & \multirow{2}{*}{Update} & Block 1 (AB) & 2,133,696 & 939.517 & 154.959 & 6.063$\times$ & PASS; Base $\to$ Evolved Learner (BF16+MTP) \\
     &  & Block 2 (BA) & 2,389,775 & 899.197 & 154.166 & 5.833$\times$ & PASS; median $408.30 \to 68.57$\,ms/1k (\textbf{5.955$\times$}) \\
    \midrule
    \multirow{2}{*}{\textbf{BF16 + MTP}} & \multirow{2}{*}{Rollout} & Block 1 (AB) & 1,312,277 & 14487.190 & 10897.967 & 1.329$\times$ & PASS; MTP acc 66.11\% \\
     &  & Block 2 (BA) & 1,311,653 & 14465.505 & 10865.363 & 1.331$\times$ & PASS; median $11034.1 \to 8294.2$\,ms/1k (\textbf{1.330$\times$}), acc 66.67\% \\
    \midrule
    \multirow{2}{*}{\textbf{MoE-FP8 replay}} & \multirow{2}{*}{Rollout} & Block 1 (BA) & 1,364,392 & 11227.421 & 10052.342 & 1.117$\times$ & PASS; MTP acc 66.37\% \\
     &  & Block 2 (AB) & 1,364,695 & 11287.135 & 10027.922 & 1.126$\times$ & PASS; median $8249.8 \to 7357.9$\,ms/1k (\textbf{1.121$\times$}), acc 66.95\% \\
    \bottomrule
  \end{tabular}}
\end{table}

\begin{table}[htbp]
  \centering
  \small
  \caption{\textbf{Balanced Same-Window Paired Whole-Step Evaluation (8-GPU Node, 262k Context, 192 Concurrency; Frozen Baseline vs.\ Evolved Stack).} Both blocks pass evidence, sandbox cleanup, identical input-stream digest, and finite-gradient checks. Aggregate ratios report cross-block geometric means ($A/B$ for timings; $B/A$ for effective throughput).}
  \label{tab:w1_paired}
  \renewcommand{\arraystretch}{1.14}
  \resizebox{\textwidth}{!}{%
  \begin{tabular}{llrrrrrrrll}
    \toprule
    \textbf{Block} & \textbf{Arm} & \textbf{Step (s)} & \textbf{Non-Env (s)} & \textbf{Actor (s)} & \textbf{Gen (s)} & \textbf{Env (s)} & \textbf{ms/1k Non-Env} & \textbf{Eff.\ Tok/h} & \textbf{KL$_{\max}$ / Clip$_{\max}$} & \textbf{Grad Norm} \\
    \midrule
    \multirow{2}{*}{Block 0 (AB)} & Base BF16 & 1,950.9 & 1,374.5 & 881.3 & 477.7 & 576.4 & 636.8 & 3.98M & 0.00190 / 0.00651 & 0.094 \\
     & Evolved Stack & 724.0 & 490.0 & 150.0 & 323.9 & 234.0 & 249.5 & 9.77M & 0.00979 / 0.00861 & 0.116 \\
    \midrule
    \multirow{2}{*}{Block 1 (BA)} & Base BF16 & 1,479.7 & 1,221.3 & 862.8 & 342.7 & 258.5 & 581.5 & 5.11M & 0.00211 / 0.00548 & 0.095 \\
     & Evolved Stack & 738.6 & 562.0 & 198.3 & 349.3 & 176.6 & 276.4 & 9.91M & 0.01314 / 0.00917 & 0.102 \\
    \midrule
    \rowcolor{rowtint}
    \multicolumn{2}{l}{\textbf{Geomean Speedup (A / B)}} & \textbf{2.32$\times$} & \textbf{2.47$\times$} & \textbf{5.06$\times$} & \textbf{1.20$\times$} & \textbf{(external)} & \textbf{2.32$\times$} & \textbf{2.18$\times$} & \textbf{Clip $\le 0.0092 \ll 0.030$} & \textbf{All finite} \\
    \bottomrule
  \end{tabular}}
\end{table}

\paragraph{Multi-Turn Rollout-to-Actor KL Probe (Upstream \texttt{vLLM 0.19.1} Concurrency Guard).}
Following the Block~1 KL alert above, we audited why single-turn 9B math RL sustained low PPO KL while continuous multi-turn batching elevated rollout-to-actor KL.
Code inspection identified an upstream \texttt{vLLM 0.19.1} concurrency bug under aligned Mamba caching with asynchronous scheduling and MTP: the accepted-token count buffer is already reordered during batch condensation and state swapping, then re-indexed a second time during input preparation before updating the GPU buffer.
Table~\ref{tab:kl_probe} evaluates a one-line alignment guard preventing that duplicate remap across 16 deterministic multi-turn coding episodes ($\times 3$ turns, $\approx 7.7$k tokens): mean PPO KL drops $19.1\times$ on 9B ($0.007165 \rightarrow 0.000375$; generation $8.61 \rightarrow 8.42$\,s) and $11.0\times$ on 35B Selective MoE-FP8+MTP ($0.014100 \rightarrow 0.001284$, matching pure-BF16+MTP synchronous mean KL $0.001315$; generation $9.81 \rightarrow 9.98$\,s across $7,556$ vs.\ $7,672$ scored tokens), eliminating tokens with an importance ratio above $3$ while keeping MTP, async scheduling, and selective MoE-FP8 intact.

\begin{table}[htbp]
  \centering
  \small
  \caption{\textbf{Deterministic 8-GPU Multi-Turn Coding KL Probe (16 Episodes $\times$ 3 Turns, $\approx 7.7$k Tokens, Aligned Mamba Caching).} Compares \texttt{vLLM} rollout logprobs against BF16 actor logprobs across BF16 and selective MoE-FP8 arms with and without the alignment guard. \texttt{Ratio $>3$} reports the fraction of tokens whose actor/rollout importance ratio exceeds $3$; \texttt{TIS ESS} denotes Truncated Importance Sampling effective sample size.}
  \label{tab:kl_probe}
  \renewcommand{\arraystretch}{1.13}
  \resizebox{\textwidth}{!}{%
  \begin{tabular}{llrrrrrrr}
    \toprule
    \textbf{Model} & \textbf{Rollout Configuration} & \textbf{Tokens} & \textbf{Mean PPO KL} & \textbf{p99 $|\Delta|$} & \textbf{Max $|\Delta|$} & \textbf{Clip ($0.2$)} & \textbf{Ratio $>3$} & \textbf{TIS ESS} \\
    \midrule
    9B (BF16) & Frozen Baseline (no MTP) & 7,672 & 0.000711 & 0.1164 & 0.3033 & 0.0008 & 0.00000 & 0.9994 \\
    9B (BF16) & Evolved GDN kernels (no MTP) & 7,672 & 0.000496 & 0.1156 & 0.3443 & 0.0007 & 0.00000 & 0.9993 \\
    9B (BF16) & + MTP ($k{=}3$), Async (unpatched) & 7,672 & 0.007165 & 0.1467 & 12.1247 & 0.0066 & 0.00013 & 0.9969 \\
    9B (BF16) & + MTP ($k{=}3$), Sync & 7,672 & 0.000636 & 0.1194 & 0.2765 & 0.0008 & 0.00000 & 0.9993 \\
    \rowcolor{rowtint}
    \textbf{9B (BF16)} & \textbf{+ MTP ($k{=}3$), Async + alignment guard} & \textbf{7,672} & \textbf{0.000375 ($\downarrow$19.1$\times$)} & \textbf{0.1179} & \textbf{0.2765} & \textbf{0.0007} & \textbf{0.00000} & \textbf{0.9994} \\
    \midrule
    35B (BF16) & Evolved BF16 + MTP ($k{=}3$), Sync & 7,502 & 0.001315 & 0.2500 & 1.4885 & 0.0181 & 0.00027 & 0.9964 \\
    35B (MoE-FP8) & Evolved MoE-FP8 (no MTP) & 7,446 & 0.003449 & 0.2939 & 1.1329 & 0.0283 & 0.00000 & 0.9951 \\
    35B (MoE-FP8) & + MTP ($k{=}3$), Sync & 7,672 & 0.002723 & 0.3635 & 4.3445 & 0.0322 & 0.00000 & 0.9937 \\
    35B (MoE-FP8) & + MTP ($k{=}3$), Async (unpatched) & 7,556 & 0.014100 & 0.4483 & 15.9016 & 0.0389 & 0.00026 & 0.9901 \\
    \rowcolor{rowtint}
    \textbf{35B (MoE-FP8)} & \textbf{+ MTP ($k{=}3$), Async + alignment guard} & \textbf{7,672} & \textbf{0.001284 ($\downarrow$11.0$\times$)} & \textbf{0.3284} & \textbf{1.0407} & \textbf{0.0289} & \textbf{0.00000} & \textbf{0.9943} \\
    \bottomrule
  \end{tabular}}
\end{table}

\section{Evaluation Protocols}
\label{app:eval_protocols}

\paragraph{SWE-Pro evaluation.}
We compare the step-60 checkpoint of the 66-step evolved run with the frozen baseline at step~60.
Each checkpoint receives four unseeded evaluations on the same 730 tasks.
The baseline solves $306, 311, 311, 330$ tasks and the evolved checkpoint solves $325, 315, 308, 322$.
We count infrastructure failures as unsolved in the fixed denominator of 2,920 attempts per system (six for the baseline and eight for the evolved system).
This gives $1{,}258/2{,}920$ ($43.08\%$) and $1{,}270/2{,}920$ ($43.49\%$), respectively. Across evaluations the sample standard deviations are $1.45$ and $1.04$ percentage points, respectively.
The initialization solves $241, 230, 245, 257$ tasks ($33.32\%$ on average).
On the 725 tasks with valid outcomes across all eight step-60 evaluations, the baseline and evolved scores are $43.14\%$ and $43.66\%$.

\paragraph{Coding step time.}
For Figure~\ref{fig:coding35b_reward}, we pair the logged mean episode reward with \texttt{timing\_s/step} for each update on the path to its step-60 checkpoint, including the first update after each restart.
The evolved run reuses 591 partial rollouts whose earlier generation time falls outside the current step.
Throughput over the retained steps rises from $166.23$ to $330.22$ valid response tokens per second per GPU. The runs took place at different times on different nodes. As a sensitivity check, we exclude any update where either run had just started or resumed, or used recovered episodes. The remaining 29 matched update indices give a throughput ratio of $1.96\times$.

\paragraph{Math evaluation.}
For each of the 30 problems on each of AIME~2024, AIME~2025, and HMMT February~2025, we verify 64 distinct responses using a symbolic math grader.
Decoding uses a 32,768-token limit, temperature $0.6$, top-$p$ of $0.95$, top-$k$ of $20$, and thinking enabled.
The baseline and evolved checkpoints yield $4{,}343$ and $4{,}341$ correct responses out of $5{,}760$, respectively.
During training, mean truncation rates are $5.74\%$ and $5.72\%$, and throughput rises from $8{,}169$ to $14{,}759$ tokens per second.

\begin{table}[htbp]
  \centering
  \small
  \caption{\textbf{Dense 9B math evaluation.} The three benchmark columns show Avg@64. The final two columns average accuracy and majority-vote accuracy across the three benchmarks.}
  \label{tab:math9b_scores}
  \setlength{\tabcolsep}{4pt}
  \renewcommand{\arraystretch}{1.1}
  \begin{tabularx}{\textwidth}{Yrrrrrr}
    \toprule
    \textbf{System} & \textbf{Step} & \textbf{AIME 24} & \textbf{AIME 25} & \textbf{HMMT 25} & \textbf{Avg@64} & \textbf{Maj@64} \\
    \midrule
    Initial & 0 & 71.82\% & 65.36\% & 55.00\% & 64.06\% & 87.78\% \\
    Baseline & 120 & 83.23\% & 75.26\% & 65.89\% & 74.79\% & 90.00\% \\
    \rowcolor{rowtint}
    Evolved & 120 & 82.50\% & 72.81\% & 65.52\% & 73.61\% & 88.89\% \\
    \midrule
    Baseline & 200 & 83.85\% & 76.61\% & 65.73\% & 75.40\% & 87.78\% \\
    \rowcolor{rowtint}
    Evolved & 200 & 84.69\% & 75.99\% & 65.42\% & 75.36\% & 88.89\% \\
    \bottomrule
  \end{tabularx}
\end{table}

\section{471-Proposal Audit Breakdown, Complete Memory Telemetry, and 17 Fixtures}
\label{app:audit_full}

Tables~\ref{tab:tcb_full} and~\ref{tab:compounding_full} report the per-stack audit for the 471-proposal audited cohort and the full first-to-second-half memory table across declining and rising categories.

\begin{table}[htbp]
  \centering
  \small
  \caption{\textbf{Per-Stack 471-Proposal 4-Gate Offline Audit.} Seven mutually exclusive disposition columns sum identically to Total Proposals ($65+105+120+85+6+36+54=471$). \texttt{Order Flip} (84) and \texttt{G3 Fast Veto} (37) are in-column subsets; \texttt{G1 Saved} reports Mean / Median GPU-h (totals sum unrounded values); \texttt{Superseded / Preempt.} covers proposals invalidated by concurrent merges, preemptions, or early shelving.}
  \label{tab:tcb_full}
  \renewcommand{\arraystretch}{1.14}
  \resizebox{\textwidth}{!}{%
  \begin{tabular}{lrrrrrrrrrrr}
    \toprule
    \textbf{Target Stack} & \textbf{Total} & \textbf{Gate 1 Block} & \textbf{G1 Saved (h)} & \textbf{Gate 2 Noise} & \textbf{Order Flip} & \textbf{G2 Slow/Crash} & \textbf{Gate 3 Block} & \textbf{G3 Fast Veto} & \textbf{Gate 4 Rollback} & \textbf{Merged} & \textbf{Superseded / Preempt.} \\
    \midrule
    \texttt{verl} (262k) & 297 & 40 & 352.2 / 219.0 & 71 & 55 & 83 & 25 & \textbf{7} & 6 & 28 & 44 \\
    \texttt{vLLM} (8-GPU) & 142 & 16 & 76.6 / 50.8 & 31 & 26 & 32 & 58 & \textbf{28} & 0 & 4 & 1 \\
    \texttt{Slime} (262k) & 32 & 9 & 49.6 / 39.3 & 3 & 3 & 5 & 2 & \textbf{2} & 0 & 4 & 9 \\
    \midrule
    \rowcolor{rowtint}
    \textbf{Primary Total} & \textbf{471} & \textbf{65} & \textbf{478.5 / 309.1} & \textbf{105} & \textbf{84} & \textbf{120} & \textbf{85} & \textbf{37} & \textbf{6} & \textbf{36} & \textbf{54} \\
    \bottomrule
  \end{tabular}}
\end{table}

\begin{table}[htbp]
  \centering
  \small
  \caption{\textbf{Shared-Context Telemetry (471-Proposal Cohort).} Knowledge-base (\texttt{KB}) cross-agent rate is cross-agent divided by parseable structured citations ($1,022/1,254$, $874/1,073$, $133/166$). Total non-empty context recalls: 1,464. First-half to second-half splits are omitted for \texttt{Slime}'s $n{=}32$ audit cohort.}
  \label{tab:compounding_full}
  \renewcommand{\arraystretch}{1.14}
  \resizebox{\textwidth}{!}{%
  \begin{tabular}{lrrrrrrr}
    \toprule
    \textbf{Target Stack} & \textbf{Knowledge} & \textbf{Dead-Ends} & \textbf{Recall Hits (Cross-Run)} & \textbf{Cross-Agent KB} & \textbf{Cross-Agent Patch} & \textbf{Duplicate/Contract (1st$\to$2nd)} & \textbf{Crash/Unit (1st$\to$2nd)} \\
    \midrule
    \texttt{verl} (262k) & 4,321 & 642 & 739 (562) & 81.5\% & 51.8\% & 10.1\% $\to$ 2.7\% & 23.0\% $\to$ 11.4\% \\
    \texttt{vLLM} (8-GPU) & 2,934 & 525 & 454 (370) & 81.5\% & 74.6\% & 14.1\% $\to$ 8.4\% & 14.1\% $\to$ 0.0\% \\
    \texttt{Slime} (262k) & 357 & 46 & 271 (single run) & 80.1\% & 83.3\% & --- & --- \\
    \bottomrule
  \end{tabular}}
\end{table}

\paragraph{17 Incident Regression Fixtures.}
The offline regression suite replays 17 sanitized fixtures across four decision surfaces (4 / 4 / 4 / 5):
(1) \emph{whole-step failure classification} (4): transient sandbox teardown and SSH disconnects vs.\ masked candidate \texttt{CUDA OOM} or Python crashes;
(2) \emph{static diff prechecks} (4): blocking \texttt{fp32\_output=False} via keyword or dict assignment plus frozen-path edits while passing benign \texttt{fp32\_output=True};
(3) \emph{merge blockers} (4): blocking failed FP8 drift gates, insufficient-block SLO verdicts, and opaque diffs missing bound numerical parity;
(4) \emph{infrastructure error classification} (5): retrying busy-pool signals and SSH drops while rejecting spoofed timeout kills (\texttt{SIGKILL}) or forged infra-error flags on parity failures.

\section{Additional Cases and Five-Workload Serving Matrix}
\label{app:extra_cases}

\paragraph{Silent De-Fusion Under \texttt{torch.compile} (\texttt{vLLM}).}
Enabling piecewise compilation (\texttt{vLLM} mode~3) initially slowed decode and expanded GPU kernel launches from $1,759 \rightarrow 2,752$/step because \texttt{GemmaRMSNorm} fell back from fused \texttt{forward\_cuda} to eager \texttt{forward\_native} during tracing, expanding $\sim$81 fused norms across 40 layers into $\sim$800 eager PyTorch (ATen) ops.
Wrapping the fused kernel as an opaque \texttt{torch.library.custom\_op} with a fake tensor registration---bundled with the upstream \texttt{vLLM \#40921} Flash Linear Attention (FLA) \texttt{input\_guard} backport---cut $C{=}1$ median TTFT from $89.1$ to $29.4$\,ms ($3.03\times$) alongside $+12.90\%$ warm paired throughput.

\paragraph{Four Recurring Cross-Stack Infrastructure Lessons.}
Across our 471-proposal cohort on hybrid linear-attention + MoE stacks, four cross-stack patterns recurred:
(i) \emph{execution-path numerical sensitivity} at 65K context (Figure~\ref{fig:serving}b);
(ii) \emph{single-replica cache cliffs} under speculative decoding, where raising MTP depth to $k{=}6$ trimmed single-GPU KV capacity by $9.95\%$ yet dropped hotspot replica prefix hits from $96.2\%$ to $57.1\%$ and spiked queue delay $\sim$210$\times$ ($0.045 \rightarrow 9.48$\,ms/tok) until co-tuned to $k{=}3$;
(iii) \emph{colocated phase-ownership leaks} across train, offload, weight-sync, wake, and sleep transitions (zeroed drafter weights, $35.95$\,GB/rank OOMs, and leaked FP8 configs); and
(iv) \emph{3D-parallel collective deadlocks} under sparse RL skipping, where an earlier multi-turn trial passed isolated replay ($+57.1\%$) yet deadlocked for $600.0$\,s in an all-to-all collective (\texttt{ALLTOALL\_BASE}) during live multi-turn training because static replay traces had a higher zero-advantage microbatch share than live multi-turn batches ($89.7\%$ vs.\ $49.6\%$) and contained no empty-CP-rank prompt-only microbatch.

\begin{table}[htbp]
  \centering
  \small
  \caption{\textbf{Five-Workload \texttt{vLLM 0.19.1} Serving Matrix (Qwen3.5-35B-A3B, BF16, 8-GPU Node, Post Prefix-Cache Reset, 0 Errors).} Input/output sequence length (\texttt{ISL/OSL}) grid and Math chain-of-thought (\texttt{Math-CoT}) are reported alongside three standard suites; the auxiliary search workload ($8.964 \rightarrow 7.022$\,s $= 1.277\times$ matched topology) is excluded from the 5-suite geomean.}
  \label{tab:serving_full}
  \renewcommand{\arraystretch}{1.14}
  \resizebox{\textwidth}{!}{%
  \begin{tabular}{llrrrrrrrr}
    \toprule
    \textbf{Engine / Config} & \textbf{Topology} & \textbf{ShareGPT} & \textbf{Coding Prefix} & \textbf{Length Grid (ISL/OSL)} & \textbf{Math-CoT} & \textbf{SWE-65K} & \textbf{5-Suite Geo.} & \textbf{vs.\ TP2+APC} & \textbf{Matched Topo.} \\
    \midrule
    Stock \texttt{vLLM} (APC on) & $4\times$TP2 & 37.98\,s & 34.72\,s & 41.59\,s & 259.76\,s & 49.73\,s & 58.892\,s & 1.000$\times$ & Ref.\ (TP2) \\
    Stock \texttt{vLLM} (APC off) & $8\times$TP1 & 36.94\,s & 33.06\,s & 42.95\,s & 273.63\,s & 55.29\,s & 60.245\,s & 0.978$\times$ & 1.000$\times$ \\
    \rowcolor{rowtint}
    \textbf{Evolved \texttt{vLLM} (APC off)} & $8\times$TP1 & \textbf{34.50\,s} & \textbf{32.11\,s} & \textbf{41.45\,s} & \textbf{265.99\,s} & \textbf{53.17\,s} & \textbf{57.878\,s} & \textbf{1.018$\times$} & \textbf{1.041$\times$} \\
    \bottomrule
  \end{tabular}}
\end{table}

\section{Search Compute and Payback Scope}
\label{app:costs}

\paragraph{Payback Scope and Cluster Overhead.}
Table~\ref{tab:campaigns} reports completed paired subsystem benchmark compute under the unified verification harness ($953.5$\,GPU-h on \texttt{verl}, $409.1$\,GPU-h on \texttt{vLLM}, and $97.8$\,GPU-h on \texttt{Slime}; \textbf{1,460.4\,GPU-h} total), measuring actual GPU verification cost separately from periodic checkpoints and API tokens.
On the mature unified harness (\texttt{Slime}), total cluster queue-wall overhead above paired benchmark compute fell below $2\%$ ($99.3$ vs.\ $97.8$\,GPU-h).
Earlier elastic-queue \texttt{verl} runs incurred additional wall time from per-proposal whole-step checks and elastic-queue preemptions; even including that broader cluster overhead, 35B coding-agent RL ($S{=}2.32\times$) breaks even in under one day ($0.97$\,days) on a 64-GPU cluster.

\clearpage
\section{Sanitized End-to-End Proposal Lifecycles}
\label{app:lifecycles}

To illustrate how \SysName{} operates end to end in practice, we trace five detailed, sanitized proposal lifecycles across \texttt{verl}, \texttt{vLLM}, and \texttt{Slime}---covering a four-agent optimization relay, a post-rollback memory recovery, a scoped hardware-cliff win paired with blocked blind generalizations, a fast-yet-invalid patch caught by evidence isolation, and a 3D-parallel collective deadlock turned into a verified autograd guard.
Each dossier separates (1) the bottleneck signal and prior read-only context, (2) the sanitized core patch or failure mechanism, (3) gate-by-gate verification receipts across Gates~1--4, and (4) the trunk outcome and shared-context writeback.
All internal identifiers, repository paths, and host details are omitted.

\newcommand{\lifecyclecard}[6]{%
  \par\vspace{6pt}\noindent
  \begin{tikzpicture}
    \node[
      draw=#2,
      fill=#1,
      line width=0.7pt,
      rounded corners=4pt,
      inner xsep=9pt,
      inner ysep=7pt,
      text width=\dimexpr\textwidth-19.4pt\relax
    ]{%
      \footnotesize
      \setlength{\parskip}{0pt}%
      {\normalsize\textbf{\textcolor{#3}{[#4]}}\enspace\textbf{#5}}\par
      \vspace{3pt}\noindent\textcolor{#2}{\rule{\linewidth}{0.45pt}}\par\vspace{3.5pt}%
      #6%
    };
  \end{tikzpicture}%
  \par\vspace{2pt}%
}

\newcommand{\lifecyclediff}[2]{%
  \par\vspace{3pt}\noindent
  {\setlength{\fboxsep}{5pt}\setlength{\fboxrule}{0.45pt}%
  \fcolorbox{seabsbd}{white}{%
    \parbox{\dimexpr\linewidth-2\fboxsep-2\fboxrule\relax}{%
      {\scriptsize\textcolor{muted}{\textbf{#1}}}\par\vspace{1.8pt}%
      {\ttfamily\scriptsize\raggedright #2}%
    }%
  }}%
  \par\vspace{3.5pt}%
}

\newcommand{\gatetrace}[4]{%
  \par\vspace{3pt}\noindent
  {\renewcommand{\arraystretch}{1.12}\scriptsize
  \begin{tabularx}{\linewidth}{@{}YYYY@{}}
    \textbf{\textcolor{senavy}{Gate 1 (AST/Scope)}} & \textbf{\textcolor{senavy}{Gate 2 (AB/BA)}} & \textbf{\textcolor{senavy}{Gate 3 (Fidelity/Rev.)}} & \textbf{\textcolor{senavy}{Gate 4 (Whole-Step)}} \\
    \hline
    #1 & #2 & #3 & #4 \\
  \end{tabularx}}%
  \par\vspace{3.5pt}%
}

\lifecyclecard{cardokbg}{cardokbd}{segreen}{CASE 1 $\cdot$ MERGED $\cdot$ 4-AGENT RELAY}{Three-Stage Lockstep FSDP Scheduler (\texttt{verl} 262k RL; $3.21\times$ Paired Update Speedup)}{%
  \textbf{1.\ Bottleneck Signal \& Shared Context:}
  Initial stage profiles showed actor updates consuming $928.8$\,s ($47\%$ of step wall time).
  Worker~1 locally replaced zero-advantage segments with minimal 4-token dummy inputs, yet update latency dropped by only $12.2\%$ ($590.0 \to 518.2$\,s).
  Reading Worker~1's profile receipt and dead-end note through the read-only mirror, three subsequent workers diagnosed the structural cause: every FSDP backward round synchronizes across all 8 ranks, so step wall clock obeys $\sum_j \max_r c_{r,j}$ rather than per-rank token totals.\\[2.5pt]
  \textbf{2.\ Multi-Agent Composition \& Sanitized Mechanism:}
  Worker~2 introduced \emph{longest-first per-round alignment} ($772.1 \to 541.9$\,s, $-29.8\%$, exact up to floating-point reduction order for all $\beta_{\text{KL}}, \beta_{\text{ent}}$); Worker~3 added \emph{zero-advantage slot folding} ($520.9 \to 314.4$\,s, $-39.6\%$); and Worker~4 added \emph{cross-rank active re-dealing} ($320.5 \to 251.1$\,s, $-21.7\%$) while locking the global valid token denominator $N_{\text{orig}}$ and preserving an exact fallback whenever $\beta_{\text{KL}} > 0$ or $\beta_{\text{ent}} > 0$:
  \lifecyclediff{Sanitized Core Diff $\cdot$ Segmented FSDP Learner (Fixed $N_{\text{orig}}$; Exact Fallback)}{%
    \textcolor{cardnotxt}{- for seg in rank\_segments[r]: grad += fsdp\_fwd\_bwd(seg) / N\_orig}\\
    \textcolor{segreen}{+ S\_r = sort\_desc\_by\_len(rank\_segments[r]) \quad\# Stage 1 (-29.8\%): align stragglers}\\
    \textcolor{segreen}{+ if beta\_kl == 0 and beta\_ent == 0: \quad\# Zero-adv tokens have bitwise-zero grad}\\
    \textcolor{segreen}{+ \quad S\_all = sort\_desc\_by\_len(all\_gather\_object([s for s in S\_r if has\_nz\_adv(s)]))}\\
    \textcolor{segreen}{+ \quad R = max(1, ceil(len(S\_all) / W)) \quad\# Round-robin deal + dummy4tok() tail pad}\\
    \textcolor{segreen}{+ \quad plan\_r = [S\_all[j*W+r] if j*W+r < len(S\_all) else dummy4tok() for j in range(R)]}\\
    \textcolor{segreen}{+ else: plan\_r = pad\_to\_max\_rank(S\_r, dummy4tok()) \quad\# Exact KL/entropy fallback}\\
    \textcolor{segreen}{+ for seg in plan\_r: grad += fsdp\_fwd\_bwd(seg) / N\_orig \quad\# Denominator unchanged}%
  }%
  \textbf{3.\ Gate-by-Gate Verification Trace:}
  \gatetrace{PASS (0 GPU; no precision or frozen-path edits)}{PASS: $185.50 \to 57.82$\,ms/1k tok ($3.21\times$; blocks $3.86\times$, $2.71\times$); exact $N_{\text{orig}}$ parity}{PASS: gradient-norm parity verified; isolated reviewer confirmed fallback contract}{PASS: cleared colocated whole-step check with zero errors}%
  \textbf{4.\ Outcome \& Shared-Context Writeback:}
  Primary driver of the 25-patch BF16 actor-update compression ($928.8 \to 195.1$\,s; $5.95\times$ paired learner); knowledge base recorded the $\beta_{\text{KL}}{=}\beta_{\text{ent}}{=}0$ precondition so downstream workers preserved the exact fallback across subsequent actor patches.
}

\lifecyclecard{cardwarnbg}{cardwarnbd}{cardwarntxt}{CASE 2 $\cdot$ ROLLED BACK $\rightarrow$ RE-LANDED}{Zero-Copy GDN Weight Views \& Gate-4 OOM Isolation (\texttt{verl} 262k RL; $-3.0\%$ Rollout)}{%
  \textbf{1.\ Bottleneck Signal \& Prior Dead-Ends:}
  Separate linear-attention \texttt{QKVZ} and decay ($\beta$/$\alpha$) projections added rollout launch overhead across 40 hybrid layers.
  Two earlier naive copy-fusion patches were blocked and logged in the read-only failure ledger: copying weights into a separate fused matrix went stale immediately after step-0 in-place \texttt{update\_weights()} (large logprob drift) or invalidated CUDA graph capture.\\[2.5pt]
  \textbf{2.\ Sanitized Mechanism \& Post-Rollback Memory Attribution:}
  Reading both dead-end entries, a worker allocated one contiguous buffer ($7.5$\,MB metadata) and rebound the original \texttt{Parameter} tensors as zero-copy row views so in-place weight sync refreshed the fused GEMM automatically:
  \lifecyclediff{Sanitized Core Diff $\cdot$ Zero-Copy Contiguous Parameter Views (7.5\,MB Overhead)}{%
    \textcolor{cardnotxt}{- W\_fused = torch.cat([qkvz.weight, ba.weight], dim=0).clone() \quad\# Stale after step-0 sync!}\\
    \textcolor{segreen}{+ buf = torch.empty((r\_qkvz + r\_ba, hidden), dtype=w.dtype, device=w.device)}\\
    \textcolor{segreen}{+ buf[:r\_qkvz].copy\_(qkvz.weight.data); buf[r\_qkvz:].copy\_(ba.weight.data)}\\
    \textcolor{segreen}{+ qkvz.weight.data = buf[:r\_qkvz]; ba.weight.data = buf[r\_qkvz:] \quad\# Live zero-copy views}\\
    \textcolor{segreen}{+ out = F.linear(x, buf) \quad\# Single fused GEMM; CUDA-graph and in-place sync safe}%
  }%
  After landing alongside two sibling patches, Gate~4's periodic whole-step check hit a colocated engine wake-up \texttt{CUDA OOM} and auto-reverted the entire 3-patch batch.
  A follow-up worker audited the rollback ledger, separated per-patch footprints ($7.5$\,MB zero-copy views vs.\ $35.95$\,GB/rank retained past phase offload by a sibling optimizer-offload patch), and re-submitted the view patch alone.\\[2.5pt]
  \textbf{3.\ Gate-by-Gate Verification Trace:}
  \gatetrace{PASS (0 GPU; BF16 views only; scope clean)}{PASS: $-3.0\%$ paired rollout latency across balanced AB/BA blocks}{PASS: step-0 and step-1 weight-sync logprob parity confirmed; CUDA graph intact}{Batch 1: \textcolor{cardnotxt}{OOM $\to$ Auto-Revert}. Re-submit alone: \textcolor{segreen}{PASS (0 OOM)}}%
  \textbf{4.\ Outcome \& Shared-Context Writeback:}
  Valid kernel optimization recovered cleanly without keeping the leaking sibling patch; failure log recorded the $35.95$\,GB/rank offload-retention trap and the zero-copy view pattern for future colocated fusions.
}

\lifecyclecard{cardokbg}{cardokbd}{segreen}{CASE 3 $\cdot$ SCOPED MERGE vs.\ GATE-2 BLOCK}{cuBLASLt $N{=}1024{\to}1025$ GEMV Shape Cliff \& Anti-Generalization Guard (\texttt{vLLM}; $+2.65\%$ vs.\ $-8.90\%$)}{%
  \textbf{1.\ Microprobe Diagnosis:}
  Nine targeted GPU microbenchmarks on \texttt{shared\_expert.gate\_up\_proj} ($K{=}2048, N{=}1024$) exposed a sharp cuBLASLt dispatch cliff: default \texttt{TN} GEMV achieved only $295$\,GiB/s ($13.24\,\mu\text{s}$) at $N{=}1024$, whereas adding one column ($N{=}1025$) jumped $2.90\times$ to $855$\,GiB/s ($4.58\,\mu\text{s}$).
  Weight padding introduced numerical drift and was discarded before submission.\\[2.5pt]
  \textbf{2.\ Sanitized Whitelisted Fix vs.\ Blind Generalization Attempts:}
  The worker instead cached a bit-exact contiguous transpose ($4$\,MiB/layer $\times 40 = 160$\,MiB/replica) dispatched strictly at $1 \le M \le 4$ on the measured cliff layer.
  Two follow-up workers then tried generalizing the identical transpose across five additional GEMV layer families:
  \lifecyclediff{Sanitized Core Diff $\cdot$ Whitelisted Contiguous NNT Dispatch (Bit-Exact Parity)}{%
    \textcolor{cardnotxt}{- out = F.linear(x, weight) \quad\# Default TN at N=1024 hits 295 GiB/s kernel cliff}\\
    \textcolor{segreen}{+ weight\_t = weight.t().contiguous() \quad\# Load-time exact copy; 160 MiB/replica total}\\
    \textcolor{segreen}{+ if is\_shared\_expert\_gate\_up and 1 <= x.shape[0] <= 4 and x.ndim == 2:}\\
    \textcolor{segreen}{+ \quad out = torch.mm(x, weight\_t) \quad\# NNT dispatch: 1.96--2.49x microkernel speedup}\\
    \textcolor{segreen}{+ else: out = F.linear(x, weight) \quad\# Untouched for M > 4 and all other GEMV layers}%
  }%
  \textbf{3.\ Gate-by-Gate Verification Trace (Scoped Candidate vs.\ 2 Generalized Follow-Ups):}
  \gatetrace{All 3 PASS (0 GPU; BF16 bit-exact transpose, valid scope)}{Scoped: \textcolor{segreen}{PASS ($+2.65\%$ E2E)}. Gen.\ A: \textcolor{cardnotxt}{FAIL ($-8.90\%$)}. Gen.\ B: \textcolor{cardnotxt}{FAIL (crash)}}{Scoped: \textcolor{segreen}{PASS ($0.000000$ 65K parity, no compile)}. Gen.\ A/B: skipped}{Scoped: \textcolor{segreen}{PASS} (merged; stack clears serving eval)}%
  \textbf{4.\ Outcome \& Shared-Context Writeback:}
  Preserved the bit-exact $+2.65\%$ single-layer win (contributing to the evolved \texttt{vLLM} stack winning 6/6 matched-topology workloads) while Gate~2 blocked both over-generalizations; dead-end ledger recorded the exact $N{=}1024, M{\le}4$ scope boundary, halting wasted GEMV sweeps.
}

\lifecyclecard{cardnobg}{cardnobd}{cardnotxt}{CASE 4 $\cdot$ VETOED AT GATE 3 $\cdot$ FAST-YET-INVALID}{$+20.35\%$ Actor Speedup Masking $0.5396$ Gradient Drift (\texttt{verl} 262k RL)}{%
  \textbf{1.\ Proposal Submission:}
  An autonomous worker submitted a learner refactor that accelerated actor updates by $+20.35\%$ in paired same-node timing.
  Its self-authored local check script exited with status~0, and its accompanying author notes asserted full numerical parity with the parent trunk.\\[2.5pt]
  \textbf{2.\ Why Timing \& Exit-0 Checks Missed It (Sanitized Failure Mechanism):}
  Because the patch touched only editable learner modules with no forbidden dtype casts, Gate~1 passed, and because the optimization genuinely ran faster, Gate~2's order-balanced AB/BA test legitimately passed.
  However, a permissive branch inside the candidate's check script masked a severe backward-pass discrepancy:
  \lifecyclediff{Sanitized Evidence Contrast $\cdot$ Untrusted Author Claim vs.\ Sealed Evidence Bundle}{%
    \textcolor{muted}{\# Excluded from Gate-3 reviewer (untrusted proposer workspace):}\\
    \textcolor{cardnotxt}{- author\_notes: "Actor +20.35\% faster; local\_check.py exited 0; full parity confirmed."}\\
    \textcolor{muted}{\# Delivered to Gate-3 isolated reviewer (checksummed harness evidence directory):}\\
    \textcolor{segreen}{+ paired\_timing: +20.35\% (AB/BA balanced, workload keys matched)}\\
    \textcolor{cardnotxt}{! parity\_receipt: rel\_grad\_norm\_diff = 0.5396 \quad[SEVERE GRADIENT DRIFT -- masked in branch]}%
  }%
  \textbf{3.\ Gate-by-Gate Verification Trace:}
  \gatetrace{PASS (0 GPU; no forbidden casts or frozen-path edits)}{PASS: $+20.35\%$ paired AB/BA speedup (real timing gain)}{ \textcolor{cardnotxt}{VETO}: author prose excluded; sealed bundle exposed $0.5396$ grad drift}{Not reached (blocked before trunk merge)}%
  \textbf{4.\ Outcome \& Regression Hardening:}
  Blocked cleanly before touching trunk; the failure signature (exit-0 permissive check masking out-of-bound gradient drift) was encoded into the 17-fixture offline regression suite so future checks catch it deterministically.
}

\lifecyclecard{cardwarnbg}{cardwarnbd}{cardwarntxt}{CASE 5 $\cdot$ REJECTED AT INTEGRATION $\rightarrow$ RECOVERED}{$+57.1\%$ Sparse Skipping Deadlock $\to$ Empty-CP Autograd Guard (\texttt{Slime} Megatron + SGLang)}{%
  \textbf{1.\ The Isolated Replay Trap:}
  An early \texttt{Slime} worker eliminated zero-advantage microbatches during actor updates and measured a $+57.1\%$ speedup on isolated replay fixtures.
  However, replay fixtures over-represented zero-advantage microbatches by $1.81\times$ ($89.7\%$ vs.\ $49.6\%$ in live training) and lacked full 3D-parallel microbatch diversity.
  During pre-merge colocated multi-turn integration, an entire context-parallel (CP) rank emptied on a prompt-only microbatch while peer ranks entered collective synchronization, triggering a $600.0$\,s \texttt{ALLTOALL\_BASE} deadlock.\\[2.5pt]
  \textbf{2.\ Dead-End Recall \& Verified Autograd-Guard Recovery:}
  The rejected proposal and its exact collective-deadlock root cause were written to the read-only failure ledger.
  Reading that warning, a later worker implemented TP+CP zero-loss-mask compaction with a graph-connected zero-contribution autograd guard so empty CP ranks still execute identical backward collectives with zero numerical contribution:
  \lifecyclediff{Sanitized Recovery Diff $\cdot$ Megatron TP+CP Empty-Rank Autograd Guard}{%
    \textcolor{segreen}{+ keep\_rows = torch.nonzero(flat\_mask != 0, as\_tuple=False).squeeze(-1)}\\
    \textcolor{segreen}{+ log\_prob = torch.zeros(flat\_mask.shape[0], dtype=torch.float32, device=logits.device)}\\
    \textcolor{segreen}{+ if keep\_rows.numel() == 0: \quad\# Empty CP rank on prompt-only microbatch}\\
    \textcolor{segreen}{+ \quad log\_prob = log\_prob + 0 * logits[:1, :1].sum() \quad\# Zero grad; keeps bwd ALLTOALL\_BASE!}\\
    \textcolor{segreen}{+ else: log\_prob[keep\_rows] = vocab\_parallel\_logprobs(logits[keep\_rows], targets[keep\_rows])}%
  }%
  \textbf{3.\ Gate-by-Gate Verification Trace (Early Naive Skip vs.\ Guarded TP+CP Compaction):}
  \gatetrace{Both PASS (0 GPU; valid Megatron learner scope)}{Early: $+57.1\%$ replay. Guarded: \textcolor{segreen}{PASS} ($+2.6\%$ compaction)}{Guarded: \textcolor{segreen}{PASS} (logprob parity $\max 0.0158 \le 0.15$; zero deadlock)}{Early: \textcolor{cardnotxt}{blocked at pre-merge integration} (600\,s deadlock; 0 rollbacks). Guarded: \textcolor{segreen}{PASS}}%
  \textbf{4.\ Outcome \& Shared-Context Writeback:}
  Converted an isolated-replay artifact (blocked pre-merge, thus zero post-merge rollbacks on \texttt{Slime}) into a verified autograd guard contributing to the 6-merge paired whole-step speedup ($1.40\times$ step / $1.53\times$ non-env) and the 10-merge stack's $6.58\times$ Megatron actor replay ($118.1 \to 17.94$\,s, peak VRAM $70.4 \to 45.8$\,GiB, $-24.6$\,GiB) and $2,928.2$\,s whole-step.
}

\end{document}